\documentclass[10pt,journal,compsoc]{IEEEtran}

\ifCLASSOPTIONcompsoc
  \usepackage[nocompress]{cite}
\else
  \usepackage{cite}
\fi

\usepackage[T1]{fontenc}
\usepackage{graphicx}
\usepackage{amsmath,amssymb}
\usepackage{wasysym}
\usepackage{booktabs}
\usepackage[table]{xcolor}
\usepackage{tabularx}
\usepackage{placeins}
\usepackage{float}
\usepackage{stfloats}
\usepackage{algorithm}
\usepackage{algpseudocode}
\algrenewcommand\algorithmicrequire{\textbf{Input:}}
\algrenewcommand\algorithmicensure{\textbf{Output:}}
\usepackage{url}

\graphicspath{{figures/}}
\definecolor{FlowWriterBlue}{RGB}{235,243,250}

\title{FlowWriter: Online Handwritten Text Line Generation by Integrating Glyphs into Flow}

\author{Min-Si~Ren,
        Yan-Ming~Zhang,
        Yi~Chen,
        Jing-Yu~Liu,
        P.~Shivakumara,
        and~Cheng-Lin~Liu%
\IEEEcompsocitemizethanks{%
\IEEEcompsocthanksitem M.-S. Ren, Y.-M. Zhang, Y. Chen, and C.-L. Liu are with the School of Artificial Intelligence, University of Chinese Academy of Sciences, Beijing 100049, China.
\IEEEcompsocthanksitem M.-S. Ren, Y.-M. Zhang, Y. Chen, and C.-L. Liu are also with the State Key Laboratory of Multimodal Artificial Intelligence Systems (MAIS), Institute of Automation, Chinese Academy of Sciences, Beijing 100190, China.
\IEEEcompsocthanksitem Jing-Yu Liu is with Renmin University of China, Beijing, China.
\IEEEcompsocthanksitem P. Shivakumara is with the University of Salford, Salford, U.K.
\IEEEcompsocthanksitem E-mail: renminsi17@mails.ucas.ac.cn;\newline
\{ymzhang, yi.chen, liucl\}@nlpr.ia.ac.cn; liujingyu2023@ruc.edu.cn;\newline
s.palaiahnakote@salford.ac.uk.
\IEEEcompsocthanksitem Yan-Ming Zhang is the corresponding author.}%
}

\IEEEtitleabstractindextext{%
\begin{abstract}
    Online handwriting generation must coordinate character shapes, spacing, and pen motion while preserving text and writer style. Chinese poses a particular challenge with thousands of complex characters whose shapes vary with context. We present \textit{FlowWriter}, a conditional flow matching framework that generates an entire line from text and a handwriting reference. Its strongly tagged representation labels each trajectory point with its character instance during generation. Boundary tokens and local progress distinguish adjacent occurrences of the same character. A writer-conditioned predictor allocates points per character, and a curriculum progresses from isolated characters to authentic lines. Post-training combines style and character recognition rewards to improve writer similarity and readability. On 4,000 Chinese lines from 200 held-out writers, FlowWriter achieves 64.3\% writer identification accuracy, 93.6\% accurate rate, and 94.0\% correct rate. A separate English model achieves 94.1\% character accuracy and a 42.2\% style score on 1,087 IAM-OnDB lines from 36 held-out writers. For Chinese recognition, 100K generated lines yield accuracy close to that obtained with 800K lines assembled from isolated characters using real layouts. Together, these results demonstrate the framework's applicability to both writing systems and the utility of jointly generated trajectories for recognition training.
\end{abstract}


}

\begin{document}

\maketitle

\IEEEdisplaynontitleabstractindextext
\IEEEpeerreviewmaketitle

\section{Introduction}
\label{sec:introduction}

Handwriting conveys both textual content and the characteristics of an individual writer. Online handwritten text line generation seeks to reproduce both by synthesizing the ordered pen movements of a complete line from prescribed text and a handwriting reference. To reproduce a writer's style, the model must capture stroke order, pen lifts, rhythm, and movement across character boundaries. The resulting trajectories can convert text into writer-specific digital ink for editing, interactive completion, personalized note taking, and stylus-based content creation \cite{aksan2018deepwriting,aksan2020cose}. They also provide synthetic training data for handwritten text recognition, including variation in character shapes, spacing, connections, and textual context \cite{liu2011casia,yin2013icdar,kang2021content}. Complete line generation is essential for these applications because it preserves the contextual variation of continuous writing beyond isolated glyphs, while explicit correspondence between characters and trajectory intervals enables local editing and annotation.

\begin{figure*}[!t]
    \centering
    \includegraphics[width=\textwidth]{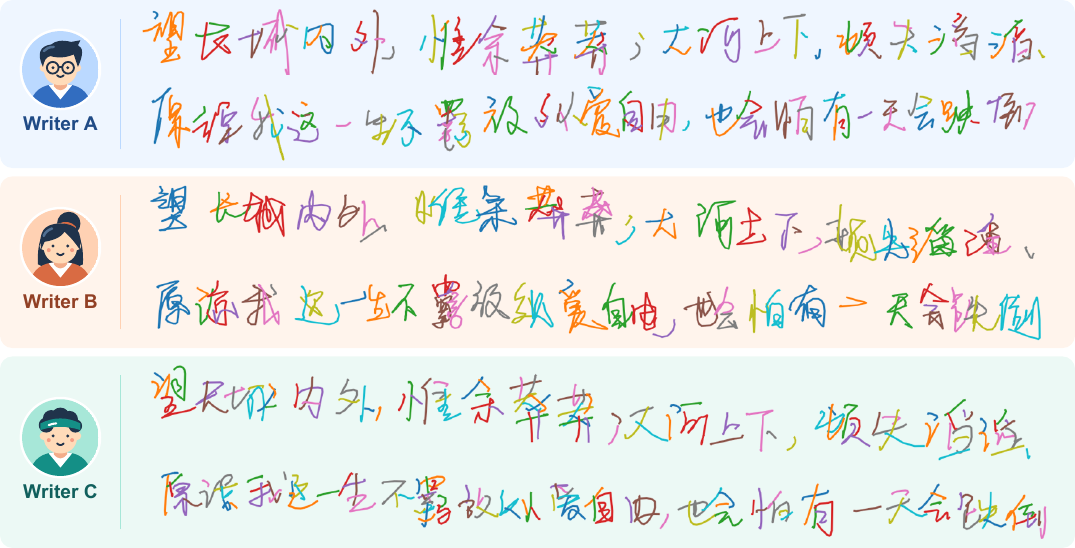}
    \caption{Online Chinese handwriting generated by FlowWriter in the styles of three writers (A--C). Each shaded band shows the same two lines of text for one writer. Colors distinguish successive strokes within each line.}
    \label{fig:handwritten_lines}
\end{figure*}

Online English handwriting generation has been relatively well studied. Its central difficulties include modeling cursive connections between letters, coordinating word spacing, and preserving writer-specific temporal and stylistic variation over long trajectories. Autoregressive and diffusion-based models have established effective formulations for these problems \cite{graves2013generating,aksan2018deepwriting,luhman2020diffusion,das2023chirodiff}. Chinese text line generation shares these difficulties but introduces substantially greater structural and data complexity. Its vocabulary spans thousands of glyphs with complex stroke and component structures \cite{zhang2017drawing,2021Write,ren2023diff,dai2023disentangling}, and character frequencies are long-tailed. In our Chinese training split, the most frequent 10\% of observed character classes account for 63\% of all character instances (Sec.~\ref{sec:character_line_curriculum}), leaving far fewer examples of rare glyphs. A generator must therefore learn complex and infrequent glyphs from uneven coverage while maintaining coherent layout and contextual variation across complete lines, as illustrated in Fig.~\ref{fig:handwritten_lines}. Fewer studies have addressed writer-conditioned generation of complete Chinese lines than of English lines \cite{ren2025decoupling,pan2026diffink}. Table~\ref{tab:line_method_overview} compares our conference system OLHWG, DiffInk, and FlowWriter.

\begin{table}[H]
    \centering
    \caption{Online Chinese text line generators. End-to-end denotes joint line synthesis.}
    \label{tab:line_method_overview}
    \footnotesize
    \setlength{\tabcolsep}{4pt}
    \newcommand{\comparisonSmile}{\textcolor{green!45!black}{\scalebox{1.22}{\smiley}}}
    \newcommand{\comparisonFrown}{\textcolor{red!75!black}{\scalebox{1.22}{\frownie}}}
    \begin{tabular}{lccl}
        \toprule
        Method & Space & End-to-end & Target length \\
        \midrule
        OLHWG \cite{ren2025decoupling} & Trajectory & No~\comparisonFrown & Variable~\comparisonSmile \\
        DiffInk \cite{pan2026diffink} & Latent & Yes~\comparisonSmile & Favors longer lines~\comparisonFrown \\
        \rowcolor{FlowWriterBlue}
        \textbf{FlowWriter} & Trajectory & Yes~\comparisonSmile & Variable~\comparisonSmile \\
        \bottomrule
    \end{tabular}
\end{table}

OLHWG generates individual trajectories and places them with a separate layout planner. This design supports variable target lengths, but independent glyph generation limits the modeling of pen motion across character boundaries. DiffInk generates the line jointly in a learned latent space and prioritizes longer lines in its training corpus \cite{pan2026diffink}. Figure~\ref{fig:qualitative_line_generation}(b) illustrates its weaker performance on short targets. These limitations motivate a generator that combines joint line synthesis with explicit character correspondence.

We introduce \textit{FlowWriter}, a conditional flow matching framework that models pen motion across character boundaries while retaining the trajectory interval assigned to each character. A writer-conditioned duration predictor allocates points to each character. Our strongly tagged representation makes these intervals explicit to the generator through boundary tokens and local progress, even when adjacent characters share the same identity. Chinese and English models share the architecture and trajectory representation and use separate vocabularies and training data.

To help the model learn rare Chinese characters, we first train it on class-balanced samples of isolated glyphs. We then train it on authentic line fragments to capture the spacing and pen movements of continuous writing. During post-training, we adapt DiffusionNFT~\cite{zheng2026diffusionnft} to combine a line-level style reward with recognition feedback on individual character intervals.

We evaluate FlowWriter on Chinese and English text lines and analyze individual model components on the Chinese benchmark. On 4,000 Chinese lines from 200 held-out writers, FlowWriter achieves 64.3\% line style score (Line SC), 93.6\% recognition accurate rate (AR), and 94.0\% recognition correct rate (CR). On 1,087 English lines from 36 held-out IAM-OnDB writers, the separately trained English model achieves 94.06\% character accuracy and 42.23\% style score. In our Chinese recognition study (Sec.~\ref{sec:results_downstream}), adding 100K synthetic lines yields 91.30\% AR and 92.00\% CR, close to 91.60\% AR and 92.10\% CR with 800K lines composed from isolated characters using real line layouts.

This article extends our ICLR 2025 work~\cite{ren2025decoupling}. We retain its multiscale style conditioning and replace the separate glyph generator and layout planner with a single model for the entire line. We make three contributions.
\begin{itemize}
    \item We formulate joint line generation with explicit correspondence between characters and trajectory intervals. Strongly tagged conditions distinguish adjacent repetitions and allow direct access to each character's trajectory for local supervision. A character-to-line curriculum transfers glyph structures learned from class-balanced samples to continuous handwriting.
    \item We adapt reward-based post-training to online handwriting by combining a line-level style reward with character recognition feedback. This improves readability while retaining most of the gain in writer identification accuracy.
    \item We evaluate text line synthesis on Chinese and English handwriting, with detailed analysis of character fidelity, conditioning, training objectives, and recognition data augmentation on Chinese.
\end{itemize}

\section{Related Work}
\label{sec:related_work}

\subsection{Online Handwriting and Stroke Generation}

Before neural models, handwriting was synthesized by recombining stroke segments or learned glyphs while preserving writer style \cite{lin2007style,haines2016mytext}. Neural trajectory models describe handwriting through ordered pen movements. Graves \cite{graves2013generating} combined recurrent networks with mixture density outputs for sequence generation, including handwriting conditioned on text. Related models of vector drawings, such as sketch-rnn \cite{ha2018sketch}, learn distributions over pen displacements and states. Variational recurrent networks introduced per-step latent variables \cite{chung2015recurrent}, and DeepWriting \cite{aksan2018deepwriting} used conditional variational modeling to separate content and style for editable digital ink, while CoSE \cite{aksan2020cose} represented variable-length strokes as embeddings and modeled their composition. Decoupled style descriptors \cite{kotani2020generating} and short temporal representations \cite{tolosana2021deepwritesyn} offer further ways to represent writer variation and generate online handwriting. Other approaches use imitation learning to model pen movements and meta-learning to adapt to new writers \cite{kanda2020what,patil2022natural}.

For Chinese characters, recurrent models have learned to generate and recognize stroke sequences \cite{zhang2017drawing}, and FontRNN \cite{2019FontRNN} extended recurrent generation to personalized character sets. DeepImitator \cite{2020Imitator} introduced attention mechanisms for calligraphy imitation, while Write Like You \cite{2021Write} used metric-based meta-learning to transfer writing style. Diff-Writer \cite{ren2023diff} employed conditional diffusion for online Chinese characters, and SDT \cite{dai2023disentangling} separated writer and character styles. These approaches improve glyph generation and style transfer. Generating a full line additionally requires modeling how the glyphs interact through placement and pen motion, which is the focus of this work.

\subsection{Text Line Synthesis and Recognition}

In the image domain, adversarial synthesis has progressed from sequence-conditioned word generation and variable-length convolutional models \cite{alonso2019adversarial,fogel2020scrabblegan} to content and style disentanglement, text line awareness, and generation of arbitrary-length text \cite{kang2020ganwriting,liu2021handwritten,zdenek2021jokergan,gan2021higan}. Patch discriminators, style banks, multiscale feature fusion, and integration of global and local style features further refine stroke detail and writer consistency \cite{mattick2021smartpatch,gan2023higanplus,luo2023slogan,wang2023affganwriting,wang2025glgan}, while TextStyleBrush transfers text aesthetics from a single example \cite{krishnan2023textstylebrush}. Davis et al.\ \cite{davis2020textstyle} generate offline handwriting lines with text and style conditioning, and Kang et al.\ \cite{kang2021content} demonstrate the use of generated line images in recognition training. Attention-based models combine global and local style through transformer encoders, deformable convolution, visual archetypes, and character-specific encodings \cite{bhunia2021transformers,wang2022approach,pippi2023handwritten,vanherle2025vatrplus,zdenek2023handwritten}. Emuru uses an autoregressive Transformer for zero-shot styled text images \cite{pippi2025zeroshot}. Diffusion-based methods condition word images on text and style through latent or conditional diffusion \cite{nikolaidou2023wordstylist,zhu2023conditional,nikolaidou2024diffusionpen}, with One-DM addressing one-shot imitation and Mayr et al.\ extending latent diffusion to paragraphs \cite{dai2024onedm,mayr2025zeroshot}. Wang et al.\ \cite{wang2026templateguided} generate stylized Chinese text-line images with a diffusion cascade that first constructs a layout template and then renders the arranged glyphs as handwriting. These methods capture visual appearance, but do not directly supply the ordered pen movements and pen states needed for online handwriting.

Our conference method, OLHWG \cite{ren2025decoupling}, synthesizes online Chinese lines through a layout planner and a separate glyph generator. It offers explicit spatial control, but generating glyphs independently limits how well the model captures connections between characters. DiffInk \cite{pan2026diffink} generates complete trajectories in a learned latent space. Its InkVAE uses recognition and style classification losses to regularize the representation, and its latent diffusion Transformer conditions generation on text and a style reference. FlowWriter operates directly on trajectory points and supplies character boundaries, local progress, and point counts as explicit conditions. These conditions associate each trajectory interval with a target character while allowing the generator to model motion across interval boundaries.

Beyond synthesis quality, generated lines can supplement datasets such as CASIA-OLHWDB \cite{liu2011casia} with additional text and style combinations. Connectionist temporal classification \cite{graves2006ctc} enables recognition training from line transcriptions, making data augmentation a direct test of the utility of generated lines. Our study evaluates recognition on writers excluded from the real training data and synthetic style references.

\subsection{Diffusion and Flow Models for Trajectories}

Diffusion models learn generative processes by reversing progressive noise corruption \cite{sohl2015deep,ho2020denoising}. Early work applied diffusion to text-conditioned online handwriting \cite{luhman2020diffusion}, and ChiroDiff \cite{das2023chirodiff} extended this formulation to handwriting and other stroke data, showing how joint refinement of a trajectory supports generation and conditional manipulation. Diff-Writer \cite{ren2023diff} and DiffInk \cite{pan2026diffink} specialize diffusion for Chinese characters and lines, respectively. Joint denoising provides an alternative to autoregressive prediction of individual pen movements.

Flow matching \cite{lipman2023flow} learns a vector field along prescribed probability paths, and rectified flow \cite{liu2023rectified} studies transport using straight interpolation paths. FlowWriter uses a linear path in trajectory space. Its network predicts a clean trajectory, which is converted to a velocity for the flow matching objective and sampling. This choice is related to the direct data prediction advocated by JiT \cite{li2025back}. Explicit character conditions guide the trajectory throughout the flow, preserving correspondence between the text and generated points.

\subsection{Content and Style Supervision}

Content and style constraints can act on learned representations or on generated samples. Supervised contrastive learning \cite{khosla2020supcon} makes class identity explicit in an embedding space, and our conference model \cite{ren2025decoupling} used contrastive supervision to learn writer features. FontDiffuser \cite{yang2024fontdiffuser} combines diffusion with content aggregation and style contrastive refinement for font images. DiffInk \cite{pan2026diffink} applies recognition and style classification constraints to its trajectory autoencoder.

Reward-based post-training provides feedback on samples from an already trained generator. DDPO \cite{black2023ddpo} formulates diffusion sampling as a sequential decision process and applies policy gradients. DRaFT \cite{clark2024draft} differentiates rewards through the sampling procedure, including variants with truncated backpropagation. DiffusionNFT \cite{zheng2026diffusionnft} uses reward-weighted positive and negative objectives on generated samples under a forward noising process, avoiding likelihood evaluation and backpropagation through the complete sampling procedure. We adapt this formulation to complete handwriting lines, applying joint style and content rewards after base training to improve writer fidelity and line readability.

\begin{figure*}[!t]
    \centering
    \includegraphics[width=0.96\textwidth,height=0.52\textwidth]{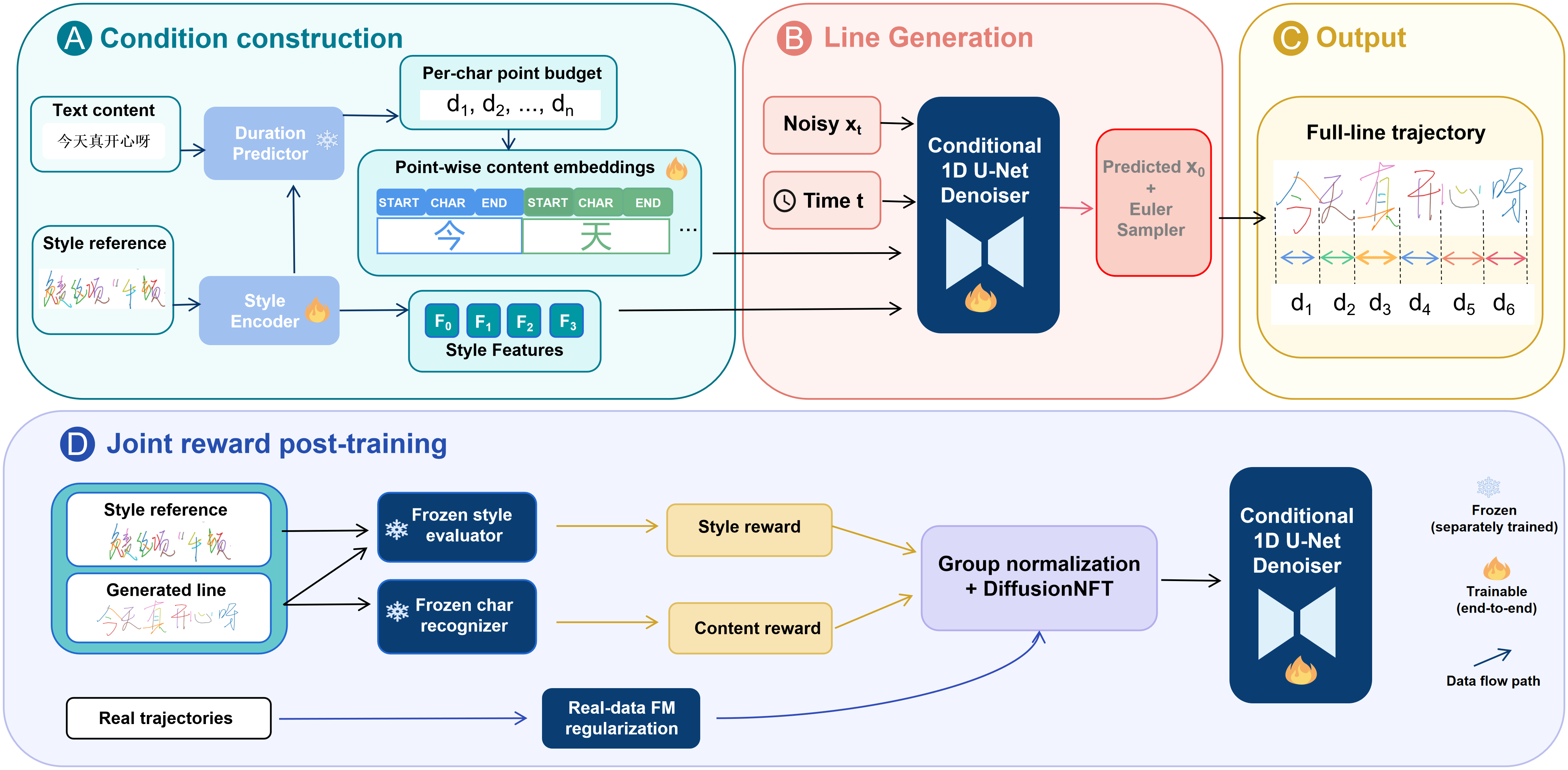}
    \caption{FlowWriter framework. (A) The duration predictor assigns per-character point budgets, which expand text into strongly tagged pointwise content embeddings; the style encoder extracts four-scale reference features. (B) A conditional one-dimensional U-Net predicts the clean whole-line trajectory from noisy input, flow time, content, and style conditions. (C) Euler sampling yields the full-line trajectory. (D) Joint reward post-training combines style and character-recognition rewards through group normalization and DiffusionNFT, with real-trajectory flow-matching regularization. Snowflakes mark frozen components and flames mark trainable components.}
    \label{fig:framework_overview}
\end{figure*}

\section{Method}
\label{sec:method}

\subsection{Problem Formulation and Overview}
\label{sec:problem_formulation}

Let $\mathbf{C}=(c_1,\ldots,c_M)$ denote a text sequence of $M$ characters from the vocabulary of the writing system, including spaces and punctuation where applicable, and let $\mathbf{X}_{\mathrm{ref}}$ be a trajectory fragment written by the target writer. Our objective is to generate a complete online handwriting line
\begin{equation}
    \mathbf{X}_0=(\mathbf{x}_0^1,\ldots,\mathbf{x}_0^L)\in\mathbb{R}^{L\times 3},
    \qquad \mathbf{x}_0^l=(\Delta x_l,\Delta y_l,s_l),
\end{equation}
where $\Delta x_l$ and $\Delta y_l$ are normalized pen displacements and $s_l\in\{-1,1\}$ indicates the pen state, with $s_l=-1$ marking the end of a stroke. Absolute coordinates are recovered by cumulative summation from an arbitrary origin, which fixes translation without changing the relative trajectory modeled by the network.

Our conference model factorized line synthesis into a layout distribution and independent glyph distributions $p(\mathcal{B}\mid\mathbf{C},\mathbf{X}_{\mathrm{ref}})\prod_i p(\mathbf{X}^{(i)}\mid c_i,\mathbf{X}_{\mathrm{ref}},\mathcal{B}_i)$, where $\mathcal{B}_i$ is the predicted bounding box of character $i$ \cite{ren2025decoupling}. In contrast, FlowWriter directly models
\begin{equation}
    p_{\theta}(\mathbf{X}_0\mid\mathbf{C},\mathbf{D},\mathbf{X}_{\mathrm{ref}}),
    \label{eq:whole_line_factorization}
\end{equation}
where $\mathbf{D}=(d_1,\ldots,d_M)$ specifies the number of points assigned to each character and $L=\sum_i d_i$. Integrating a single velocity field over the entire line allows the model to capture pen motion across character boundaries. The durations and pointwise tags described below preserve the correspondence between characters and trajectory intervals.

Equation~\eqref{eq:whole_line_factorization} describes generation with user-supplied durations. By default, a deterministic predictor computes
\begin{equation}
    \widehat{\mathbf{D}}=h_{\phi}
    (\mathbf{C},\mathbf{X}_{\mathrm{ref}}),
    \qquad
    \mathbf{X}_0\sim p_{\theta}(\cdot\mid
    \mathbf{C},\widehat{\mathbf{D}},\mathbf{X}_{\mathrm{ref}}).
    \label{eq:duration_pipeline}
\end{equation}
Users may instead specify $\mathbf{D}$ directly when explicit point allocation is required.

Figure~\ref{fig:framework_overview} summarizes FlowWriter. In panel A, the duration predictor assigns a point budget to each character, which expands the text into pointwise content embeddings, while the style encoder extracts four temporal feature scales from the reference trajectory. Panels B and C show the conditional one-dimensional U-Net and Euler integration, which produce the complete line with character intervals determined by the point budgets. Panel D illustrates reward post-training, where frozen style and character evaluators guide the generator through DiffusionNFT and a real trajectory FM loss regularizes the update (Sec.~\ref{sec:nft_post_training}). Algorithm~\ref{alg:flow_writer} summarizes training and inference.

\newcounter{flowline}
\begin{algorithm*}[t]
\caption{FlowWriter Training Schedule and Line Inference}
\label{alg:flow_writer}
\definecolor{FlowPretrain}{RGB}{239,246,254}
\definecolor{FlowJoint}{RGB}{237,249,244}
\definecolor{FlowDuration}{RGB}{255,248,232}
\definecolor{FlowReward}{RGB}{246,242,253}
\definecolor{FlowInference}{RGB}{255,242,237}
\setlength{\fboxsep}{2.5pt}
\newcommand{\flowphase}[2]{%
    \par\nointerlineskip\noindent
    \colorbox{#1}{%
        \begin{minipage}{\dimexpr\linewidth-2\fboxsep\relax}
        \begin{algorithmic}[1]
        \setcounter{ALG@line}{\value{flowline}}%
        #2%
        \setcounter{flowline}{\value{ALG@line}}%
        \end{algorithmic}
        \end{minipage}%
    }\par
}
\flowphase{white}{
\Statex \textbf{Training (four stage schedule for Chinese)}
\Require Annotated training lines $(\mathbf{X}_0,\mathbf{C},\mathbf{D})$, same-writer references $\mathbf{X}_{\mathrm{ref}}$, extracted character sets $\{\mathcal{A}_c\}$, frozen reward models $g_{\psi},p_{\omega}$, and training hyperparameters
\Ensure Trained generator $f_{\theta}$, style encoder $\mathcal{S}$, and duration predictor $h_{\phi}$
}
\flowphase{FlowPretrain}{
\Statex \textbf{I. Class balanced character pretraining}
\For{each character pretraining iteration}
    \State Sample $c\sim\mathcal{U}(\mathcal{V}_{\mathrm{tr}})$, a trajectory from $\mathcal{A}_c$, and its style reference
    \State Construct $(\mathbf{Q},\boldsymbol{\rho})$ and update $f_{\theta},\mathcal{S}$ by Eq.~\eqref{eq:fm_loss}
\EndFor
}
\flowphase{FlowJoint}{
\Statex \textbf{II. Joint line training}
\For{each line training iteration}
    \State Sample a real line fragment and its style reference, then construct $(\mathbf{Q},\boldsymbol{\rho})$ from its durations
    \State Continue updating $f_{\theta},\mathcal{S}$ by Eq.~\eqref{eq:fm_loss}
\EndFor
}
\flowphase{FlowDuration}{
\Statex \textbf{III. Duration prediction}
\State Freeze $f_{\theta},\mathcal{S}$ and train $h_{\phi}$ on reference descriptors and annotated durations (Sec.~\ref{sec:duration_control})
}
\flowphase{FlowReward}{
\Statex \textbf{IV. Joint reward post-training}
\State Freeze $h_{\phi},g_{\psi},p_{\omega}$, unfreeze $f_{\theta},\mathcal{S}$, and initialize the moving average policy
\For{each post-training iteration}
    \State Predict durations with $h_{\phi}$ and construct the shared conditions $\boldsymbol{\kappa}$
    \State Draw $K$ trajectories by Euler integration of $\mathbf{V}_{\bar\theta}$
    \State Compute style and character rewards by Eqs.~\eqref{eq:style_reward} and \eqref{eq:content_reward}, and combine them by Eq.~\eqref{eq:joint_reward}
    \State Update $f_{\theta},\mathcal{S}$ using $\mathcal{L}_{\mathrm{post}}$ in Eq.~\eqref{eq:post_training_loss}
    \State Update the moving average generator and style encoder by Eq.~\eqref{eq:ema_policy}
\EndFor
}
\flowphase{FlowInference}{
\Statex \textbf{Inference}
\Require Target text $\mathbf{C}$, style reference $\mathbf{X}_{\mathrm{ref}}$, trained models, optional point counts $\mathbf{D}$
\Ensure Generated line $\mathbf{X}_0$ and character intervals defined by $\mathbf{D}$
\If{$\mathbf{D}$ is not supplied}
    \State $\mathbf{D}\gets h_{\phi}(\mathbf{C},\mathbf{X}_{\mathrm{ref}})$
\EndIf
\State Set $L=\sum_i d_i$ and construct padded conditions $(\mathbf{Q},\boldsymbol{\rho})$ (Sec.~\ref{sec:strong_tags})
\State Draw compatible Gaussian noise $\mathbf{X}_1$ and integrate $\mathbf{V}_{\theta}$ from $t=1$ to $t=0$ using 50 Euler steps (Eq.~\eqref{eq:euler_sampling})
\State Retain the first $L$ points and binarize their pen states by sign
\State \Return $\mathbf{X}_0,\mathbf{D}$
}
\end{algorithm*}

\subsection{Strongly Tagged Content Representation}
\label{sec:strong_tags}

Following our conference model \cite{ren2025decoupling}, we assign a learned content embedding to each character category and share it across all instances of that category. During isolated character synthesis, the embedding is repeated at every trajectory point so that the denoiser receives the intended character identity throughout the sequence. The conference system generated these characters independently and placed them according to a separate layout prediction.

\begin{figure*}[t]
    \centering
    \includegraphics[width=0.96\textwidth]{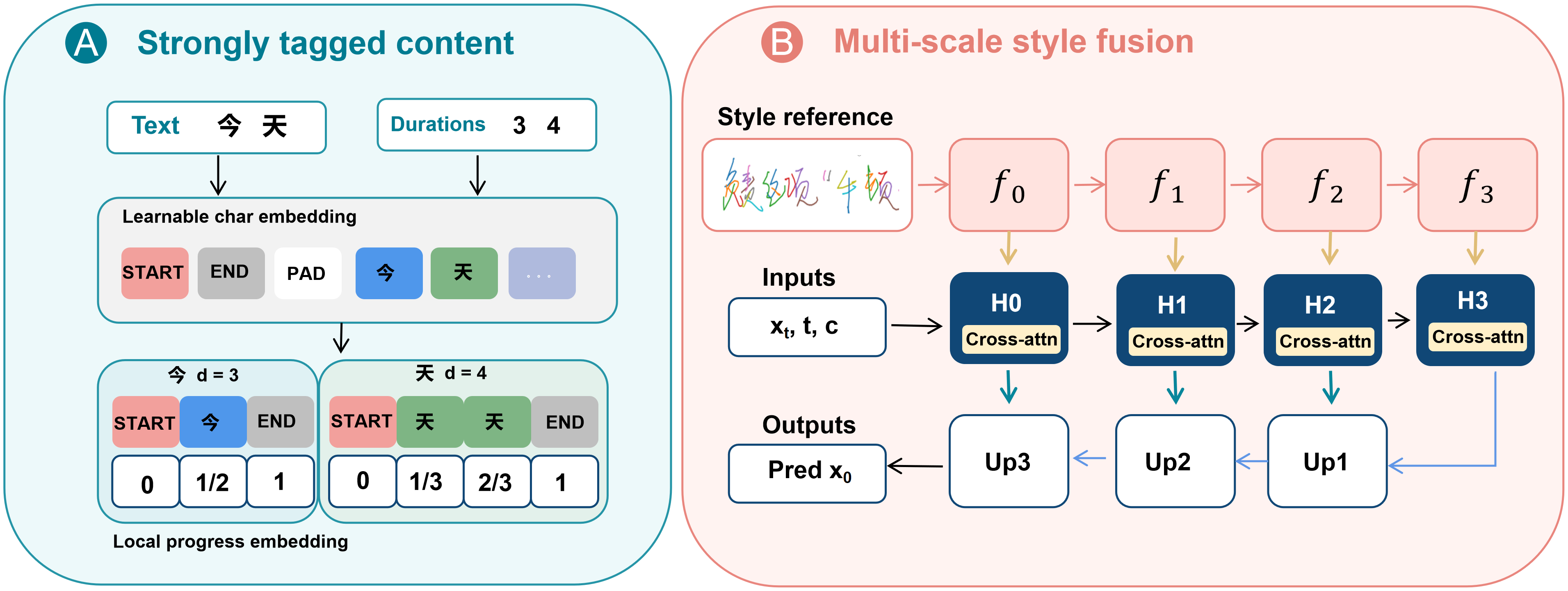}
    \caption{Content construction and multi-scale style conditioning. (A) Each character type and boundary symbol has a learned embedding. Character instances are expanded according to their durations, with dedicated start and end tokens at segment boundaries and local progress restarting for each character. (B) The reference trajectory produces four style feature scales, each fused by cross-attention with the corresponding trajectory U-Net encoder scale. Three skip connections link the encoder to the decoder, which predicts the clean trajectory.}
    \label{fig:content_style_fusion}
\end{figure*}

Our conference paper also explored joint generation by concatenating character embeddings and reported structural errors on longer lines \cite{ren2025decoupling}. A specific ambiguity arises when the same character occurs twice in succession. Let $E(c)^{[d]}$ denote $d$ copies of the embedding of character $c$, and let $\Vert$ denote concatenation. For adjacent occurrences of $c$,
\begin{equation}
    E(c)^{[d_1]} \Vert E(c)^{[d_2]} = E(c)^{[d_1+d_2]}.
    \label{eq:repeated_condition}
\end{equation}
Every division of the same total duration produces an identical sequence of category embeddings. Even if the point counts are known to the sampler, the generator cannot infer the split from these embeddings alone. We therefore encode each transition explicitly using \texttt{start} and \texttt{end} tokens and a local progress coordinate (Fig.~\ref{fig:content_style_fusion}(A)).

For each occurrence $c_i$, we place \texttt{start} and \texttt{end} at the first and last points of its $d_i$-point interval and the category token at interior points. A two-point interval, such as an English space during training, contains only the boundary tokens. In the valid sequence $\mathbf{Q}=(q_1,\ldots,q_L)$, the $i$th \texttt{end} token occurs at $b_i=\sum_{k=1}^i d_k$. With $b_0=0$, points $b_{i-1}+1$ through $b_i$ are assigned to the $i$th occurrence by construction. These indices allow the character reward in Sec.~\ref{sec:nft_post_training} to access each segment without segmenting the generated line.

For batched computation, the valid trajectory and token sequence are extended to an internal length $\widetilde L\geq L$ that is divisible by eight and hence compatible with the three temporal downsampling stages. Trajectory padding uses $(0,0,-1)$, and a dedicated end-of-sequence token marks the corresponding padding condition. Noise, progress features, and the FM loss are evaluated on this common internal length; the padded positions therefore have explicit conditions and deterministic data targets rather than forming an unobserved region. The suffix is discarded after sampling.

We further assign a normalized local progress value to every point. For the $j$th point of a segment, this value is
\begin{equation}
    \rho_{i,j}=\frac{j-1}{d_i-1}, \qquad j=1,\ldots,d_i.
    \label{eq:local_progress}
\end{equation}
Local progress resets from one to zero at every transition, including between identical characters. Thus either the token pair or the reset marks the boundary, while progress also specifies the relative position of each point within the character. The generator learns the spatial layout and connecting motion jointly.

Let $E_q$ be a learned token embedding and let $E_\rho$ be a multilayer perceptron that projects the scalar progress value. The pointwise content condition is
\begin{equation}
    \mathbf{h}_{i,j}^{\mathrm{cont}}
    = \left[E_q(q_{i,j});E_\rho(\rho_{i,j})\right].
    \label{eq:point_condition}
\end{equation}
The implementation uses a 256-dimensional token embedding and a 16-dimensional progress feature.

\subsection{Writer-Conditioned Duration Control}
\label{sec:duration_control}

The strongly tagged representation requires a duration for each character. During training, durations are measured from the character intervals in each real line. At inference, a writer-conditioned predictor estimates the point count for each character using its mean training duration $\bar d_c$ as a prior. The ablation without the predictor uses this corpus mean directly.

The learned predictor estimates a residual relative to this statistic. Writer information is supplied by the multiscale style encoder of the generator (Sec.~\ref{sec:style_conditioning}), which is learned jointly with the generator during base training and is frozen while the duration predictor is trained. Each of its four temporal feature scales is summarized by the channelwise mean and standard deviation, and a normalized 256-dimensional projection of the deepest scale is appended. A two-layer projection maps this concatenated reference descriptor to 384 dimensions. The prediction head concatenates it with a 192-dimensional character embedding and processes the resulting sequence with a lightweight one-dimensional CNN: a projection to 512 channels, four dilated convolutional blocks with dilation rates 1, 2, 4, and 8, and a per-position linear readout through a 256-dimensional hidden layer. Its scalar output is a log-duration residual $\delta_i$, from which the positive integer point budget is obtained as
\begin{equation}
    \widehat d_i=\operatorname{round}\!\left[
    \operatorname{clip}\!\left(
    \bar d_{c_i}\exp(\delta_i),4,160\right)\right].
    \label{eq:duration_prediction}
\end{equation}
For an annotated duration $d_i$, we apply Smooth L1 to the predicted and target log residuals $\delta_i$ and $\delta_i^*=\log(d_i/\bar d_{c_i})$. We add a Smooth L1 term on the corresponding ratios $\exp(\delta_i)$ and $d_i/\bar d_{c_i}$, clipped to $[0.05,5]$, with weight $0.2$.

\subsection{Conditional Trajectory Generator}
\label{sec:style_conditioning}

Given the content and duration conditions, the conditional trajectory generator synthesizes the complete line using a one-dimensional U-Net \cite{ronneberger2015unet} and a multiscale style encoder, as shown in Fig.~\ref{fig:content_style_fusion}(B). At flow time $t$, the U-Net input concatenates the noisy trajectory, the 256-dimensional token embeddings, the 16-dimensional local progress features, and a 32-dimensional sinusoidal time embedding along the channel dimension. It predicts a clean trajectory $\widehat{\mathbf{X}}_0\in\mathbb{R}^{\widetilde L\times3}$ at the same temporal resolution as the input. The style encoder conditions this prediction on $\mathbf{X}_{\mathrm{ref}}$ through a temporal feature hierarchy, preserving writer characteristics that range from local stroke geometry to line-level rhythm.

Given $\mathbf{X}_{\mathrm{ref}}$, an initial convolution followed by three stride 2 encoder blocks produces four feature sequences
\begin{equation}
    \mathcal{S}(\mathbf{X}_{\mathrm{ref}})
    =\{\mathbf{S}^{(0)},\mathbf{S}^{(1)},
    \mathbf{S}^{(2)},\mathbf{S}^{(3)}\}.
    \label{eq:style_pyramid}
\end{equation}
The trajectory U-Net follows the same hierarchy of downsampling factors, although its feature sequences may have different temporal lengths from those of the style encoder. Three blocks with stride 2 form its temporal hierarchy. Each block combines residual convolutions with dilation rates 1, 3, and 5, covering both local stroke transitions and longer contextual dependencies. Skip connections return fine temporal information to the symmetric decoder. All trajectory points are refined jointly, allowing information to pass through character boundaries.

At scale $a$, the activation $\mathbf{H}^{(a)}$ of the trajectory U-Net supplies queries, and the corresponding style sequence supplies keys and values:
\begin{equation}
    \operatorname{Attn}^{(a)}
    =\operatorname{softmax}\!\left(
    \frac{(\mathbf{H}^{(a)}W_Q^{(a)})
    (\mathbf{S}^{(a)}W_K^{(a)})^{\mathsf{T}}}{\sqrt{d_a}}
    \right)(\mathbf{S}^{(a)}W_V^{(a)}),
    \label{eq:style_attention}
\end{equation}
where $d_a$ is the key dimension for one attention head. The implementation extends Eq.~\eqref{eq:style_attention} to multiple heads. Cross-attention is applied at every resolution in the hierarchy, and each output is fused with the corresponding trajectory feature. Attention between the two sequences allows the reference to differ from the target in both text and duration. The style encoder is optimized jointly with the conditional generator and supplies the reference descriptor for the duration predictor in Sec.~\ref{sec:duration_control}; it is frozen while that predictor is trained. 

\subsection{Character-to-Line Curriculum Learning}
\label{sec:character_line_curriculum}

\begin{figure}[!t]
    \centering
    \includegraphics[width=0.86\columnwidth]{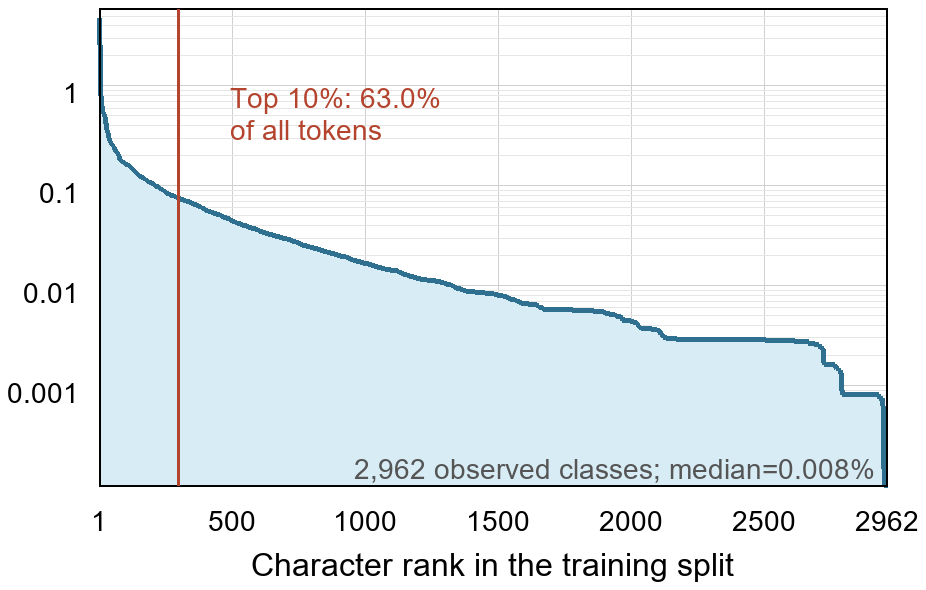}
    \caption{Rank-frequency distribution of character tokens in the line-level training split. Only character classes observed in the training split are shown. The distribution is strongly long-tailed: the most frequent 10\% of observed classes contribute 63.0\% of all valid tokens.}
    \label{fig:character_frequency_distribution}
\end{figure}

Learning whole-line trajectories requires both reliable character structures and authentic spacing, rhythm, and cross-character motion. Chinese line corpora also have a long-tailed character distribution: in our training split, the most frequent 10\% of observed classes account for 63.0\% of all valid character tokens (Fig.~\ref{fig:character_frequency_distribution}). This imbalance motivates class-balanced character pretraining before learning whole-line dynamics.

To address this imbalance, we use a two-stage curriculum that moves from characters to lines. Let $\mathcal{V}_{\mathrm{tr}}$ denote the character classes observed in the line training split and let $\mathcal{A}_c$ contain the annotated trajectories of class $c$ extracted from that split. In the first stage, we sample character classes uniformly, $c\sim\mathcal{U}(\mathcal{V}_{\mathrm{tr}})$, and then sample a trajectory from $\mathcal{A}_c$. The first and last points receive the start and end tokens, and the remaining points receive the character token. This gives each observed class equal sampling probability and increases exposure to rare glyphs during pretraining.

The second stage builds on these character structures to learn continuous writing. It initializes the generator from the isolated character model and trains it on authentic line trajectories. At each iteration, a training writer and a real text line are sampled, and the target content is a contiguous line segment with a randomly sampled character length, including single character segments. When the selected line is shorter than the sampled length, the complete line is used. These authentic fragments introduce variable durations, natural pen transitions, contextual deformation, and the spatial and temporal dependencies of continuous writing.

\subsection{End-to-End Conditional Flow Matching}
\label{sec:conditional_fm}

We learn the conditional trajectory distribution in Eq.~\eqref{eq:whole_line_factorization} with Flow Matching \cite{lipman2023flow}. Let $\mathbf{X}_0$ be an authentic line and let $\mathbf{X}_1\sim\mathcal{N}(\mathbf{0},\mathbf{I})$ have the same shape. We adopt the linear probability path
\begin{equation}
    \mathbf{X}_t=(1-t)\mathbf{X}_0+t\mathbf{X}_1,
    \qquad t\in[0,1],
    \label{eq:linear_path}
\end{equation}
whose conditional target velocity is constant:
\begin{equation}
    \mathbf{V}^{*}=\frac{\mathrm{d}\mathbf{X}_t}{\mathrm{d}t}
    =\mathbf{X}_1-\mathbf{X}_0.
    \label{eq:target_velocity}
\end{equation}
Motivated by JiT's finding that directly predicting clean data can be advantageous in a high-dimensional ambient space \cite{li2025back}, we parameterize the output of the conditional generator in Sec.~\ref{sec:style_conditioning} as a clean trajectory in the original trajectory space,
\begin{equation}
    \widehat{\mathbf{X}}_0=f_{\theta}
    (\mathbf{X}_t,t,\mathbf{Q},\boldsymbol{\rho},
    \mathbf{X}_{\mathrm{ref}}).
    \label{eq:clean_prediction}
\end{equation}
This adapts JiT's clean data parameterization from image diffusion to trajectory FM; it does not change the FM regression target. Let $\boldsymbol{\kappa}=(\mathbf{Q},\boldsymbol{\rho},\mathbf{X}_{\mathrm{ref}})$ collect the conditions. We convert the clean prediction into its implied velocity through
\begin{equation}
    \mathbf{V}_{\theta}(\mathbf{X}_t,t;\boldsymbol{\kappa})
    =\frac{\mathbf{X}_t-\widehat{\mathbf{X}}_0}{\max(t,\epsilon)},
    \label{eq:data_to_velocity}
\end{equation}
where $\epsilon=0.02$ prevents numerical instability near the data endpoint. The base objective is
\begin{equation}
    \mathcal{L}_{\mathrm{FM}}
    =\mathbb{E}_{\mathbf{X}_0,\mathbf{X}_1,t}
    \left[\left\|\mathbf{V}_{\theta}(\mathbf{X}_t,t;\boldsymbol{\kappa})-
    (\mathbf{X}_1-\mathbf{X}_0)\right\|_2^2\right].
    \label{eq:fm_loss}
\end{equation}
For each training batch, we draw five independent values of $t$ uniformly from $[0.02,1]$ and average the corresponding losses. Since $t\geq\epsilon$, Eqs.~\eqref{eq:linear_path}--\eqref{eq:data_to_velocity} give $\mathbf{V}_{\theta}-\mathbf{V}^{*}=(\mathbf{X}_0-\widehat{\mathbf{X}}_0)/t$. The velocity loss therefore trains the clean-trajectory predictor with a time-dependent weight of $1/t^2$.

Generation solves the learned ordinary differential equation from noise at $t_0=1$ to data at $t_N=0$. With a decreasing time grid, one Euler step is
\begin{equation}
    \mathbf{X}_{t_{k+1}}=\mathbf{X}_{t_k}
    +(t_{k+1}-t_k)\mathbf{V}_{\theta}
    (\mathbf{X}_{t_k},t_k;\boldsymbol{\kappa}),
    \label{eq:euler_sampling}
\end{equation}
and we use 50 steps unless otherwise stated. The trajectory is truncated according to the supplied total duration, and the continuous pen channel is converted to a binary pen state by its sign.

\subsection{Joint Style and Content Reward NFT Post-Training}
\label{sec:nft_post_training}

The FM objective in Eq.~\eqref{eq:fm_loss} fits the conditional trajectory distribution but does not directly optimize writer similarity or recognition accuracy on generated samples. We therefore adapt Diffusion Negative-aware FineTuning (DiffusionNFT) \cite{zheng2026diffusionnft} to online trajectories, combining a style reward from a frozen evaluator $g_{\psi}$ with a content reward from a frozen character recognizer $p_{\omega}$.

The style reward encoder uses the same four-scale trajectory backbone and is trained independently on the training writers with supervised contrastive learning, using two fragments from the same writer as a positive pair. The encoder and projection head are then frozen. The final Line SC metric uses a separate classifier trained from random initialization on real trajectories from the held-out writers (Sec.~\ref{sec:experiment_compared_methods}). For a generated line $\widehat{\mathbf{X}}_0^{(k)}$ and reference $\mathbf{X}_{\mathrm{ref}}$, the raw style reward is the cosine similarity between their frozen embeddings:
\begin{equation}
    r_{\mathrm{s}}^{(k)}=
    \frac{g_{\psi}(\widehat{\mathbf{X}}_0^{(k)})^{\mathsf{T}}
    g_{\psi}(\mathbf{X}_{\mathrm{ref}})}
    {\|g_{\psi}(\widehat{\mathbf{X}}_0^{(k)})\|_2
    \|g_{\psi}(\mathbf{X}_{\mathrm{ref}})\|_2}.
    \label{eq:style_reward}
\end{equation}
For the content reward, we train a variable-length character recognizer on real isolated glyph trajectories and freeze it throughout post-training. Rollouts use the fixed duration predictor throughout NFT, allowing the generator to adapt to its estimates as the style encoder evolves without retraining the predictor. The predicted point counts $d_i$ define the character intervals: let $b_0=0$, $b_i=\sum_{j=1}^{i}d_j$, and let $\widehat{\mathbf{X}}_{0,i}^{(k)}$ denote the generated segment at points $b_{i-1}+1$ through $b_i$. The reward averages the log probability of the target character across the $M$ valid intervals:
\begin{equation}
    r_{\mathrm{c}}^{(k)}=\frac{1}{M}\sum_{i=1}^{M}
    \log p_{\omega}\!\left(c_i\mid
    \widehat{\mathbf{X}}_{0,i}^{(k)}\right).
    \label{eq:content_reward}
\end{equation}
Padded duration entries and the trajectory suffix are excluded. Each crop retains the generated relative displacements and pen states and is padded to the recognizer's input length without spatial recentering. This reward encourages each duration-defined interval to contain the recognizable structure of its assigned character. Both rewards are computed on completed trajectories after base FM training.

At every post-training iteration, an exponential moving average policy $\mathbf{V}_{\mathrm{old}}=\mathbf{V}_{\bar\theta}$ draws $K=24$ trajectories for each shared content, duration, and style condition. The rollout policy is initialized from the base generator and remains frozen within an optimization step. Since the reward components have different scales, we normalize them separately within each condition group. For a reward vector $\mathbf{u}=(u^{(1)},\ldots,u^{(K)})$, define
\begin{equation}
    [\mathcal{N}_{\mathrm{grp}}(\mathbf{u})]_k
    =\frac{1}{2}+\frac{1}{2}
    \operatorname{clip}\!\left(
    \frac{u^{(k)}-\overline u}{\sigma_u+10^{-6}},-1,1
    \right),
    \label{eq:group_reward}
\end{equation}
where $\overline u$ and $\sigma_u$ are the within-group mean and standard deviation. A group whose standard deviation is below $10^{-6}$ receives the neutral value $0.5$. Let $\widetilde{\mathbf{r}}_{\mathrm{s}}=\mathcal{N}_{\mathrm{grp}}(\mathbf{r}_{\mathrm{s}})$ and $\widetilde{\mathbf{r}}_{\mathrm{c}}=\mathcal{N}_{\mathrm{grp}}(\mathbf{r}_{\mathrm{c}})$. We combine the two components with equal weights, $\alpha_{\mathrm{s}}=\alpha_{\mathrm{c}}=1.0$, and normalize the combined scores to obtain the NFT optimality weights:
\begin{equation}
    r^{(k)}=\Bigl[\mathcal{N}_{\mathrm{grp}}\!\left(
    \alpha_{\mathrm{s}}\widetilde{\mathbf{r}}_{\mathrm{s}}
    +\alpha_{\mathrm{c}}\widetilde{\mathbf{r}}_{\mathrm{c}}
    \right)\Bigr]_k.
    \label{eq:joint_reward}
\end{equation}
The second normalization keeps the final weights in $[0,1]$, and the rewards and reward networks remain fixed during the generator update.

We detach each clean trajectory from the rollout graph, pair it with a fresh Gaussian endpoint $\mathbf{X}_1$, and add noise along Eq.~\eqref{eq:linear_path} with $t\sim\mathcal{U}[0.02,1]$. Rewards, forward targets, and predictions from $\mathbf{V}_{\bar\theta}$ are also treated as constants during the gradient step. Let $\mathbf{V}_{\theta}$ be the trainable policy and let $\gamma>0$ denote the NFT guidance parameter. For compactness, the shared condition $\boldsymbol{\kappa}$ is suppressed below. The implicit positive and negative velocity fields are
\begin{align}
    \mathbf{V}_{\theta}^{+}
    &=(1-\gamma)\mathbf{V}_{\mathrm{old}}
      +\gamma\mathbf{V}_{\theta}, \\
    \mathbf{V}_{\theta}^{-}
    &=(1+\gamma)\mathbf{V}_{\mathrm{old}}
      -\gamma\mathbf{V}_{\theta}.
    \label{eq:implicit_policies}
\end{align}
Using the forward path target $\mathbf{V}^{*}$ from Eq.~\eqref{eq:target_velocity}, the trajectory adaptation objective becomes
\begin{equation}
    \begin{aligned}
    \mathcal{L}_{\mathrm{NFT}}=
    \mathbb{E}_{\boldsymbol{\kappa},k,t,\mathbf{X}_1}\Bigl[
    &r^{(k)}\|\mathbf{V}_{\theta}^{+}-\mathbf{V}^{*}\|_2^2 \\
    &+(1-r^{(k)})\|\mathbf{V}_{\theta}^{-}-\mathbf{V}^{*}\|_2^2
    \Bigr].
    \end{aligned}
    \label{eq:nft_loss}
\end{equation}
High-reward trajectories train the implicit positive field toward their forward process targets, while low-reward trajectories act through the dual negative field. Both terms update the single field $\mathbf{V}_{\theta}$ through Eq.~\eqref{eq:implicit_policies}. The formulation uses only clean rollouts and their forward-noised versions, without likelihood evaluation or storage of the complete reverse sampling path.

Reward optimization alone can shift the generator away from authentic handwriting or sacrifice content for a higher style score. We consequently retain the supervised FM objective on real trajectories and optimize
\begin{equation}
    \mathcal{L}_{\mathrm{post}}
    =\mathcal{L}_{\mathrm{NFT}}
    +\lambda_{\mathrm{real}}\mathcal{L}_{\mathrm{FM}}^{\mathrm{real}}.
    \label{eq:post_training_loss}
\end{equation}
We use $\gamma=1$ and $\lambda_{\mathrm{real}}=0.1$. After each gradient update, the rollout policy is softly updated as
\begin{equation}
    \overline{\theta}\leftarrow
    \eta_i\overline{\theta}+(1-\eta_i)\theta,
    \qquad \eta_i=\min(0.001i,0.5),
    \label{eq:ema_policy}
\end{equation}
where $i$ is the post-training iteration. The conditional style encoder remains trainable during this stage, and its rollout copy follows the same moving average update.

\section{Experimental Protocol}
\label{sec:experiments}

We evaluate online text line generation on Chinese CASIA-OLHWDB and English IAM-OnDB using the same framework with models trained separately for each vocabulary. We focus our detailed analysis on Chinese because of the complexity and diversity of its character structures. Both datasets are used to assess line readability and writer style, and the Chinese experiments further examine isolated character fidelity, model components, and the utility of synthetic lines for recognition training.

\subsection{Datasets and Splits}
\label{sec:experiment_datasets}

\begin{table*}[tp]
    \centering
    \caption{Processed online text line datasets used for generator training and evaluation. Writer counts give the training/test split.}
    \label{tab:line_datasets}
    \small
    \setlength{\tabcolsep}{4pt}
    \renewcommand{\arraystretch}{1.1}
    \begin{tabular*}{\textwidth}{@{\extracolsep{\fill}} llrrrcl @{}}
        \toprule
        Dataset & Language & Total lines & Training & Test & Writers & Character intervals \\
        \midrule
        CASIA-OLHWDB 2.0--2.2 & Chinese & 61,876 & 52,497 & 9,379 & 1,000/200 & Dataset annotations \\
        IAM-OnDB & English & 6,314 & 5,227 & 1,087 & 180/36 & Character Queries predictions \\
        \bottomrule
    \end{tabular*}
\end{table*}

\noindent\textbf{Isolated Characters.} The Chinese character benchmark follows our conference protocol \cite{ren2025decoupling}. Training uses CASIA-OLHWDB 1.0--1.2, with approximately 3.7 million characters from 1,020 writers. Testing uses the ICDAR 2013 competition set, where 60 writers each provide the 3,755 most frequent characters in GB2312-80. Character benchmark models are trained separately from the text line models.

\noindent\textbf{Chinese Text Lines.} We use a 1,200-writer subset of the processed CASIA-OLHWDB 2.0--2.2 data \cite{liu2011casia}, containing 61,876 online handwritten text lines. The first 1,000 writers contribute 52,497 training lines, and the next 200 provide 9,379 test lines. Each sample includes a trajectory, a transcription, and annotated character durations. In Stage I, we use these annotations to extract individual characters from the training lines. In Stage II, we use authentic line fragments from the same writers.

\noindent\textbf{English Text Lines.} IAM-OnDB \cite{liwicki2005iam} provides online English handwriting. We obtain character intervals from the publicly released segmentation predictions of the Transformer-based Character Queries model \cite{jungo2023character}. After preprocessing, the data contain 6,314 lines from 216 writers. The first 180 writers contribute 5,227 training lines, while the remaining 36 writers contribute 1,087 test lines. The vocabulary contains 80 ordinary characters, including spaces and punctuation. Table~\ref{tab:line_datasets} summarizes the two line datasets.

\subsection{Preprocessing and Normalization}
\label{sec:experiment_preprocessing}

An online handwriting sample is an ordered sequence of relative displacements and pen states, $\mathbf{x}^l=(\Delta x_l,\Delta y_l,s_l)$. We apply Douglas--Peucker simplification \cite{douglas1973algorithms} with $\epsilon=2$ to remove redundant points while preserving stroke ends and character boundaries. Each text line is scaled by the mean height of its five widest character segments. This character-based scale maintains consistent glyph sizes across horizontal and slanted lines and supports the transition from character pretraining to line training.

For Chinese, character intervals come from the dataset annotations. For English, the Character Queries predictions are mapped to the simplified trajectories to obtain consecutive character intervals. Each space is represented by two pen-up samples, providing a positive duration without adding visible ink. English lines with nonmonotonic character order are excluded during preprocessing. Character durations, boundary tokens, and local progress construct the strongly tagged pointwise conditions in Sec.~\ref{sec:strong_tags}. The generator uses a maximum internal trajectory length of $l_{\max}=2300$.

\subsection{Compared Methods and Metrics}
\label{sec:experiment_compared_methods}

\noindent\textbf{Compared Methods.} We compare isolated character generation with DeepImitator \cite{2020Imitator}, Diff-Writer \cite{ren2023diff}, FontRNN \cite{2019FontRNN}, Write Like You \cite{2021Write}, and SDT \cite{dai2023disentangling}. For line generation, OLHWG \cite{ren2025decoupling} combines a layout generator with a character generator, whereas DiffInk \cite{pan2026diffink} jointly generates line trajectories. We include line adaptations of Write Like You and SDT to compare independent glyph synthesis and layout composition with joint line generation. DeepWriting \cite{aksan2018deepwriting} is included in the English line comparison. Table~\ref{tab:generation_quantitative} lists the methods and their publication venues and years.

\noindent\textbf{Line Evaluation Protocol.} The Chinese evaluation contains 4,000 target lines with 74,659 characters from the 200 test writers, with 20 lines per writer. DiffInk is retrained on the Chinese training split and evaluated on these targets. The English evaluation uses all 1,087 test lines from the 36 test writers. Within each language, all methods use the same data splits, target texts, and style references. We reproduce each baseline using the settings reported in the original paper and average line scores over three sampling runs with different noise seeds. FlowWriter uses predicted character durations and 50 Euler steps. The ablation without the duration predictor uses per-character means from the training set.
All participants in the perceptual study provided informed consent prior to participation.

\noindent\textbf{Character Metrics.} Content Score (CS) is the target character classification accuracy, and Style Score (SC) is the target writer classification accuracy. Dynamic Time Warping (DTW) \cite{sakoe1978dynamic} finds a monotonic alignment between the generated and reference point sequences that minimizes the cumulative cost of matched points. We report the normalized alignment cost, with smaller values indicating closer trajectory geometry.

\noindent\textbf{Line Readability.} For each language, we use a fixed recognizer to transcribe the generated lines. Let $N$ be the target character count, and let $S$, $D$, and $I$ denote substitution, deletion, and insertion errors. Chinese Accurate Rate (AR) and Correct Rate (CR) are
\begin{equation}
    \begin{aligned}
    \mathrm{CR}&=\frac{N-D-S}{N}\times 100\%, \\
    \mathrm{AR}&=\frac{N-D-S-I}{N}\times 100\%.
    \end{aligned}
    \label{eq:ar_cr_metrics}
\end{equation}
English character error rate is $\mathrm{CER}=(S+D+I)/N$, and character accuracy is $\mathrm{CA}=(1-\mathrm{CER})\times100\%$, following the same insertion-penalized definition as AR. The recognizers and evaluation preprocessing are fixed across methods within each language. The downstream augmentation study uses a separately trained recognizer.

\noindent\textbf{Line Style.} Line Style Score (Line SC) measures target writer classification accuracy over complete generated lines. Separate classifiers are trained from random initialization on real trajectories from the 200 Chinese and 36 English test writers and then frozen for generation evaluation. They are independent of the generators and the style reward networks.

Together, these metrics assess complementary properties of the generated handwriting. Recognition accuracy measures preservation of the prescribed text, Line SC measures writer identity as captured by the style classifier, and DTW evaluates geometric correspondence on the character benchmark. We first compare generation quality across methods, then examine individual components, reference length, and the use of synthetic trajectories for recognition training.

\subsection{Implementation Details}
\label{sec:experiment_implementation}

FlowWriter uses the same strongly tagged trajectory representation and generator architecture for both languages, with a dataset-specific vocabulary. The training objectives and sampling procedure are defined in Sec.~\ref{sec:method} and Algorithm~\ref{alg:flow_writer}. Models are trained using PyTorch 2.6 and CUDA 12.4 on a single NVIDIA H800 (80GB) GPU.

\begin{table*}[tp]
    \centering
    \caption{Optimization configuration for Chinese text line generation. Reward models are trained separately and frozen during Stage IV. All stages use AdamW with gradient clipping at norm 1.0. The flow matching stages use cosine learning rate decay without warmup to the listed fraction of the initial rate; the other stages use constant rates.}
    \label{tab:implementation}
    \footnotesize
    \setlength{\tabcolsep}{3pt}
    \renewcommand{\arraystretch}{1.08}
    \begin{tabular*}{\textwidth}{@{\extracolsep{\fill}} l r l r l r @{}}
        \toprule
        Stage & Steps & Batch & Learning rate & Schedule & Weight decay \\
        \midrule
        I: class-balanced character pretraining & $10^{6}$ & 256 characters & $5\times10^{-6}$ & cosine, to 0.2\% & 0.1 \\
        II: end-to-end line training & $1.5\times10^{6}$ & 25 lines & $5\times10^{-6}$ & cosine, to 1\% & 0.1 \\
        III: writer-conditioned duration predictor & $8\times10^{3}$ & 64 writers & $10^{-3}$ & constant & $10^{-4}$ \\
        IV: joint style and content NFT & $2\times10^{4}$ & $4\times24$ rollouts & $10^{-6}$ & constant & $10^{-2}$ \\
        \bottomrule
    \end{tabular*}
\end{table*}

\noindent\textbf{Chinese Training.} Table~\ref{tab:implementation} summarizes the four stages. During line training, target character counts are sampled uniformly from 1 to 30, and each batch contains one line from each of 25 randomly selected writers. The two flow matching stages together take about two weeks of GPU time. Each NFT iteration uses 4 text conditions and 24 rollouts per condition, giving 96 trajectories, with target lengths between 5 and 10 characters. NFT takes roughly 10 hours.

\noindent\textbf{English Training.} The IAM-OnDB line generator is trained for 200,000 steps and refined for 2,500 steps of joint style and content reward NFT.

\section{Results}
\label{sec:results}

\subsection{Quantitative Comparison on Characters and Lines}
\label{sec:results_quantitative}

Table~\ref{tab:generation_quantitative} summarizes the quantitative results for Chinese characters, Chinese text lines, and English text lines.

\begin{table*}[tp]
    \centering
    \caption{Generation results for Chinese characters, Chinese text lines, and English text lines. All scores are percentages except DTW. Bold and underlined values indicate the best and second-best results in each column, respectively.}
    \label{tab:generation_quantitative}
    \footnotesize
    \setlength{\tabcolsep}{4pt}
    \renewcommand{\arraystretch}{1.13}
    \begin{tabularx}{\textwidth}{@{}>{\raggedright\arraybackslash}X l l
        *{3}{>{\columncolor{blue!4}\centering\arraybackslash}p{.06\textwidth}}
        *{3}{>{\columncolor{teal!6}\centering\arraybackslash}p{.06\textwidth}}
        >{\columncolor{orange!8}\centering\arraybackslash}p{.06\textwidth}
        >{\columncolor{orange!8}[\tabcolsep][0pt]\centering\arraybackslash}p{.06\textwidth}@{}}
        \toprule
        & & & \multicolumn{3}{c}{\cellcolor{blue!10}\textbf{Chinese characters}}
        & \multicolumn{3}{c}{\cellcolor{teal!13}\textbf{Chinese text lines}}
        & \multicolumn{2}{>{\columncolor{orange!17}[\tabcolsep][0pt]}c@{}}{\textbf{English text lines}} \\
        Method & Venue / Year & Output & CS $\uparrow$ & SC $\uparrow$ & DTW $\downarrow$
        & SC $\uparrow$ & AR $\uparrow$ & CR $\uparrow$ & CA $\uparrow$ & SC $\uparrow$ \\
        \midrule
        FontRNN \cite{2019FontRNN} & CGF 2019 & Char & 87.5 & 46.1 & 1.045 & -- & -- & -- & -- & -- \\
        DeepImitator \cite{2020Imitator} & PR 2020 & Char & 83.4 & 43.2 & 1.062 & -- & -- & -- & -- & -- \\
        Diff-Writer \cite{ren2023diff} & ICONIP 2023 & Char & 88.7 & 48.1 & 0.997 & -- & -- & -- & -- & -- \\
        Write Like You \cite{2021Write} & CGF 2021 & Char + Layout & 93.8 & 71.1 & 0.982 & 20.1 & 84.8 & 85.3 & 90.15 & 17.60 \\
        SDT \cite{dai2023disentangling} & CVPR 2023 & Char + Layout & \textbf{97.0} & \underline{94.5} & \textbf{0.880} & 28.1 & 85.4 & 86.0 & 93.15 & 28.35 \\
        OLHWG \cite{ren2025decoupling} & ICLR 2025 & Char + Layout & 89.1 & 91.8 & 0.932 & 27.5 & 85.2 & 85.7 & \underline{93.25} & 27.37 \\
        DeepWriting \cite{aksan2018deepwriting} & CHI 2018 & Line & -- & -- & -- & -- & -- & -- & 88.04 & 6.53 \\
        DiffInk \cite{pan2026diffink} & ICLR 2026 & Line & -- & -- & -- & \underline{50.7} & \underline{91.3} & \underline{91.7} & 91.05 & \underline{35.05} \\
        \textbf{FlowWriter (ours)} & -- & Line & \underline{94.3} & \textbf{95.3} & \underline{0.901} & \textbf{64.3} & \textbf{93.6} & \textbf{94.0} & \textbf{94.06} & \textbf{42.23} \\
        \bottomrule
    \end{tabularx}
    \par\smallskip
    \begin{minipage}{\textwidth}
        \footnotesize
        For line generation, Write Like You and SDT are extended with OLHWG's layout generator.
        A dash indicates an unavailable entry. DTW measures normalized trajectory distance.
        CS denotes Content Score, SC denotes Style Score at the corresponding evaluation level, and CA denotes Character Accuracy.
    \end{minipage}
\end{table*}

\noindent\textbf{Chinese Character Generation.} FlowWriter achieves the highest character Style Score of 95.3\%, exceeding SDT by 0.8 percentage points. SDT retains the best Content Score and DTW, at 97.0\% and 0.880, while FlowWriter ranks second at 94.3\% and 0.901, respectively. A writer can produce multiple plausible trajectories for the same character, so agreement with a single reference trajectory complements the classification scores when assessing generation quality. FlowWriter therefore combines the strongest writer classification with competitive content and geometry. The line experiments examine whether these capabilities persist during continuous writing.

\noindent\textbf{Chinese Line Generation.} On 4,000 Chinese targets, FlowWriter achieves 64.3\% Line SC, 93.6\% AR, and 94.0\% CR, exceeding DiffInk by 13.6, 2.3, and 2.3 percentage points, respectively. The three Char + Layout methods obtain 20.1--28.1\% Line SC despite AR of 84.8--85.4\% and CR of 85.3--86.0\%. Although SDT and OLHWG exceed 90\% SC on isolated characters, neither exceeds 28.1\% on lines. The two benchmarks use different writer populations and classifiers. The advantage of joint generators on the same line benchmark suggests that \emph{cross-character coherence contributes to writer identification}. Independent glyph synthesis and layout composition can yield plausible glyphs while missing writer-specific pen transitions and rhythm. The resulting differences in spacing and motion are visible in Fig.~\ref{fig:qualitative_line_generation}(a). FlowWriter's simultaneous gains in AR and CR further show that its style improvement accompanies better preservation of the target text.

\noindent\textbf{English Line Generation.} On all 1,087 IAM-OnDB test lines, FlowWriter achieves 94.06\% CA and 42.23\% Line SC. Its CA exceeds OLHWG by 0.81 percentage points and DiffInk by 3.01 points, while its Line SC exceeds them by 14.86 and 7.18 points, respectively. The Char + Layout methods again combine high CA (90.15--93.25\%) with low Line SC (17.60--28.35\%). DeepWriting obtains 6.53\% Line SC, illustrating that joint synthesis still requires effective content and style modeling. With models trained separately for each language, the consistent advantage over composed characters supports the role of contextual character modeling across the two writing systems.

\subsection{Main Qualitative Results}
\label{sec:results_qualitative}

We examine character transitions, target length, character correspondence, and writer style in Chinese and English handwriting. Chinese method comparisons use matched target text and style references while English examples show writer-conditioned variation on IAM-OnDB.

\begin{figure*}[tp]
    \centering
    \includegraphics[width=\textwidth]{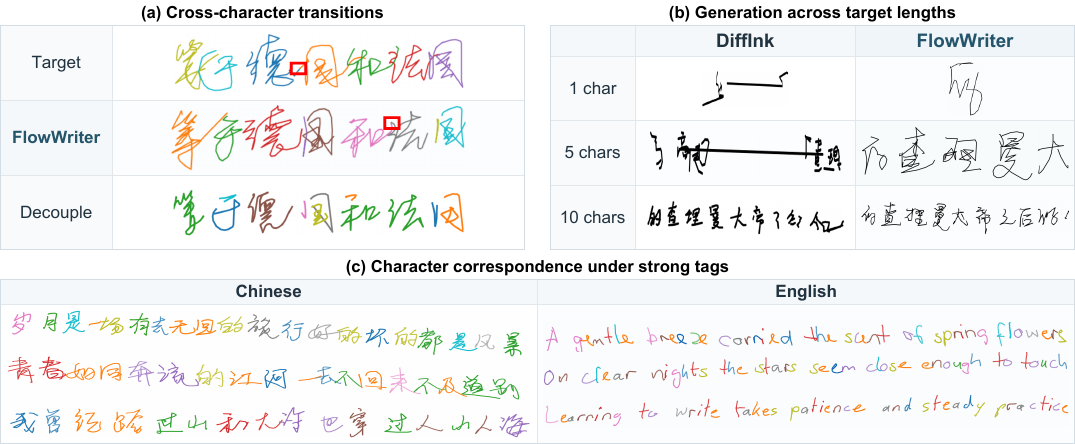}
    \caption{Online text line generation. (a) Red boxes highlight character transitions in matched samples. (b) DiffInk and FlowWriter on matched 1-, 5-, and 10-character targets. (c) Generated Chinese and English pen trajectories. Colors distinguish successive character instances, including adjacent repetitions.}
    \label{fig:qualitative_line_generation}
\end{figure*}

\noindent\textbf{Cross-Character Transitions.} We compare FlowWriter with the decoupled layout and glyph model of our conference work \cite{ren2025decoupling} in Fig.~\ref{fig:qualitative_line_generation}(a). The boxed regions show that FlowWriter reproduces the connected motion of the target handwriting, while the decoupled model produces more separated transitions. In the target and FlowWriter examples, the outgoing stroke extends rightward from the body of one glyph toward the next. Such junctions expose differences in line structure even when the individual glyphs are legible.

\noindent\textbf{Generation Across Variable Target Lengths.} We next compare target lengths under matched text and style references (Fig.~\ref{fig:qualitative_line_generation}(b)). DiffInk produces distorted trajectories at one and five characters and becomes substantially more coherent at ten. FlowWriter remains coherent at all three lengths. In the five-character DiffInk example, a long horizontal stroke spans much of the output between two clusters of strokes. The corresponding FlowWriter line has five discernible glyphs distributed across its width. FlowWriter uses the same pointwise conditions at each length and trains on fragments of 1--30 characters. These examples complement the aggregate metrics in Table~\ref{tab:generation_quantitative} by showing how the outputs change with target length.

\noindent\textbf{Character Correspondence Under Strong Tags.} Figure~\ref{fig:qualitative_line_generation}(c) shows the trajectories of adjacent repeated letters in different colors. In \textit{breeze} and \textit{seem}, the two consecutive \textit{e}'s share a category embedding, as do the two \textit{r}'s in \textit{carried}. Boundary tokens and a reset of local progress distinguish the two occurrences in each pair (Sec.~\ref{sec:strong_tags}). The point counts used during sampling give the start and end indices of each occurrence, so its trajectory can be extracted directly from the jointly generated line without post-hoc alignment.

We use these segments to supply character-level feedback during NFT. Adding this feedback to style-only NFT improves AR and CR by 4.0 and 3.9 percentage points, respectively, on an independent line recognizer (Table~\ref{tab:ablation_objective_nft}). These gains indicate that local feedback improves recognition of the complete line. The separate ablations in Sec.~\ref{sec:results_ablation} measure the incremental contribution of each boundary cue while retaining the other.

\begin{figure*}[tp]
    \centering
    \includegraphics[width=\textwidth]{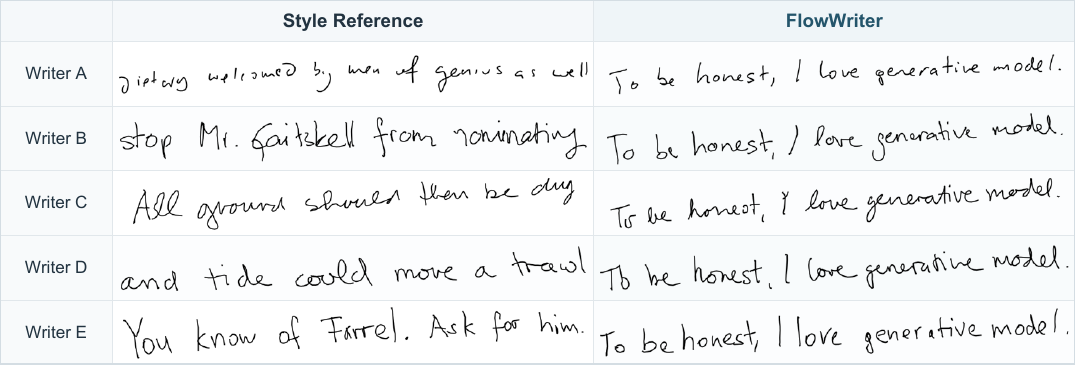}
    \caption{Writer-conditioned English line generation on IAM-OnDB. Each row pairs a style reference from a test writer with a FlowWriter sample. The target text is shared across the five writers.}
    \label{fig:english_generation_qualitative}
    \par\medskip
    \includegraphics[width=\textwidth]{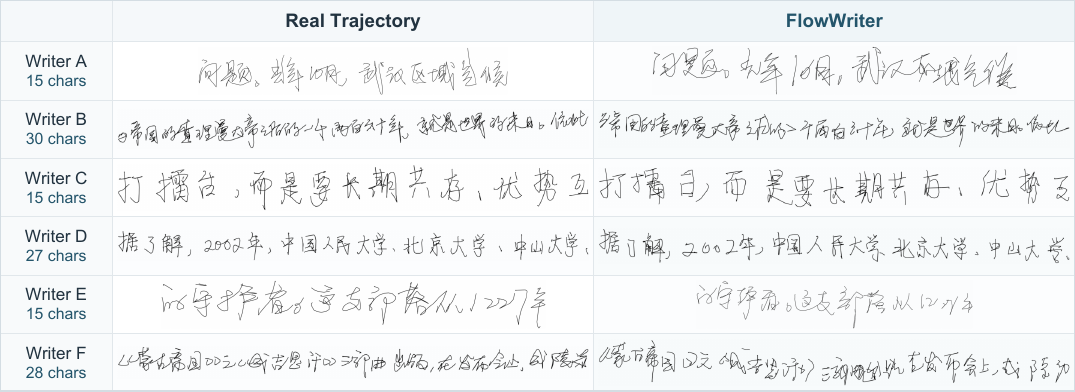}
    \caption{Real and generated trajectories for six writers with matched target text in each row. Lines from writers A, C, and E contain 15 characters each. Those from writers B, D, and F contain 30, 27, and 28 characters, respectively.}
    \label{fig:qualitative_real_vs_generated}
\end{figure*}

\noindent\textbf{Writer Style in English.} For a shared target text, the five IAM-OnDB style references induce distinct letter formations, slant, and spacing (Fig.~\ref{fig:english_generation_qualitative}). In ``generative,'' the loop of the lowercase \textit{g} descends farther below the baseline for Writer~B than for Writer~A. The letters in ``model'' are more closely joined for Writer~C and more clearly separated for Writer~E, illustrating variation in how letters are connected within a word.

\noindent\textbf{Comparison with Real Writing.} Across the six matched pairs in Fig.~\ref{fig:qualitative_real_vs_generated}, FlowWriter captures writer-specific variations in slant, spacing, and stroke density at lengths of 15--30 characters. Writer~C's pair shows upright, well-separated characters, while Writer~B's pair shows denser, more cursive forms. Some local differences remain within pairs, such as the spacing around the year in Writer~D's line. In a perceptual study, 30 participants identified the real sample in pairs of real and generated handwriting presented in randomized order. Their 52\% accuracy was close to chance.

\subsection{Ablation Studies}
\label{sec:results_ablation}

\begin{figure*}[tp]
    \centering
    \includegraphics[width=\textwidth]{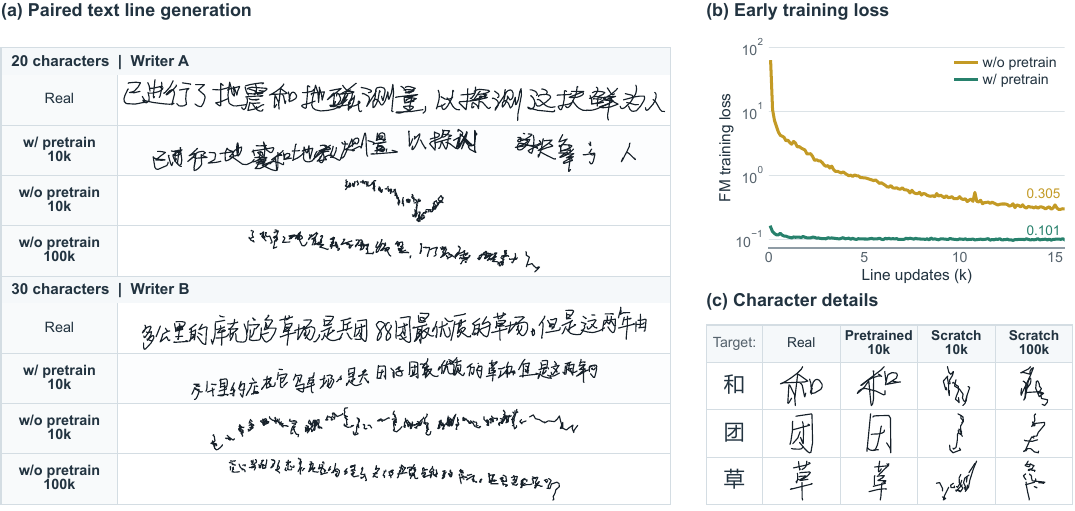}
    \caption{Effect of character pretraining on text line learning. (a) Two held-out lines with real trajectories, outputs from the pretrained model after 10k line updates, and outputs from scratch after 10k and 100k line updates. The generations share the text, style reference, point budgets, and initial noise, and use 50 Euler steps. (b) Training FM loss averaged within consecutive 100-update blocks. The horizontal axis counts line updates. (c) Three character crops from (a) illustrating glyph structure. Each trace is fitted to its cell with its aspect ratio preserved.}
    \label{fig:character_pretraining_ablation}
\end{figure*}

\noindent\textbf{Character-to-Line Curriculum.}
We first examine how isolated character pretraining affects complete line learning. One model initializes both the generator and its conditioning style encoder from the character model after $10^{6}$ updates; the other initializes both networks randomly. Both enter line training directly with character counts sampled uniformly from 1 to 30 throughout, without progressive length increases, and each retains its own learning rate schedule and writer sampler. Figure~\ref{fig:character_pretraining_ablation} compares their early line training and paired generations at 10,000 line updates, with an additional 100,000-update checkpoint for the model trained from scratch. All generations are produced before NFT.

After 10,000 line updates, the pretrained model generates recognizable glyphs arranged in coherent lines in the paired examples. The model trained from scratch produces fragmented strokes and irregular spacing. Over updates 14,001--15,000, the mean training loss is 0.102 with pretraining and 0.321 without it. On the same 20 held-out examples per length, validation loss at 10,000 updates is 0.111 versus 0.269 for 20 characters and 0.119 versus 0.520 for 30 characters.

Training from scratch continues to reduce the loss, but improvement remains gradual. On the same 30-character validation set, another 50,000 line updates reduce the loss from 0.178 at step 50,000 to 0.164 at step 100,000. The displayed lines show more consistent horizontal spacing, but many target glyphs remain distorted. The character crops show that errors persist even within individual glyphs. Class-balanced pretraining gives rare characters more exposure before the model learns contextual spacing and pen transitions, thereby improving both early optimization and glyph formation (Sec.~\ref{sec:character_line_curriculum}).

\begin{figure*}[tp]
    \centering
    \includegraphics[width=\textwidth]{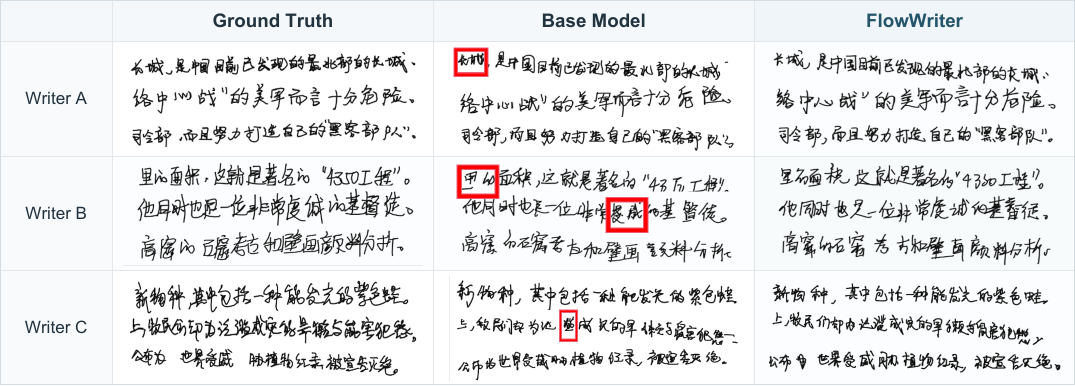}
    \caption{Joint style and content reward post-training improves local character structures. Each row shows ground truth, the base generator, and the fine-tuned FlowWriter output for the same text and writer. Red boxes mark ambiguous or distorted base structures that become better aligned with the target after fine-tuning.}
    \label{fig:nft_before_after_qualitative}
\end{figure*}

On the Chinese line benchmark, Table~\ref{tab:ablation_objective_nft} examines the flow matching objective, boundary tokens, local progress, duration prediction, and NFT rewards. All variants use the same training data, sampling protocol, and clean trajectory parameterization. The boundary-token and local-progress ablations each remove one conditioning component from the base model before NFT; the other settings are retained.

\begin{table}[tbp]
    \centering
    \caption{Ablations on Chinese text lines. All scores are percentages. Conditioning variants use the base model before NFT. Bold and underlined values indicate the best and second-best results, respectively.}
    \label{tab:ablation_objective_nft}
    \small
    \setlength{\tabcolsep}{6pt}
    \renewcommand{\arraystretch}{1.35}
    \begin{tabularx}{\columnwidth}{>{\raggedright\arraybackslash}X rrr}
        \toprule
        Variant & Line SC $\uparrow$ & AR $\uparrow$ & CR $\uparrow$ \\
        \midrule
        $\mathbf{x}_0$ loss & 27.6 & 84.7 & 85.2 \\
        $\mathbf{v}$ loss (base model) & 51.3 & 89.1 & 89.7 \\
        \midrule
        Base w/o boundary tokens & 50.9 & 88.1 & 88.7 \\
        Base w/o local progress & 51.2 & 88.9 & 89.4 \\
        Base w/o duration predictor & 48.7 & 87.9 & 88.5 \\
        \midrule
        Base + NFT (style only) & \textbf{66.3} & \underline{89.6} & \underline{90.1} \\
        \rowcolor{FlowWriterBlue}
        Base + NFT (joint, full model) & \underline{64.3} & \textbf{93.6} & \textbf{94.0} \\
        \bottomrule
    \end{tabularx}
\end{table}

\begin{figure*}[!t]
    \centering
    \includegraphics[width=\textwidth]{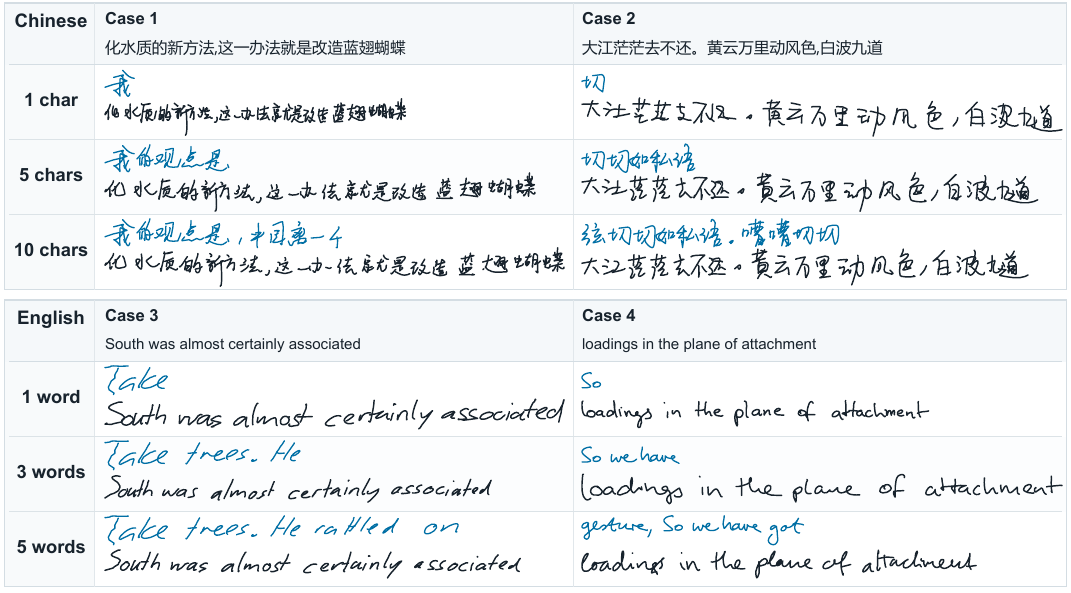}
    \caption{Paired generations with 1, 5, and 10 reference characters for two Chinese writers (top) and 1, 3, and 5 reference words for two English writers (bottom). In each pair, the upper blue trace is the style reference and the lower black trace is the generated text line. Within each case, the target text is fixed. Examples were selected for their comparatively flat line layouts.}
    \label{fig:style_reference_length_examples}
    \par\medskip
    \begin{minipage}[t]{0.49\textwidth}
        \vspace{0pt}
        \centering
        \includegraphics[width=\linewidth]{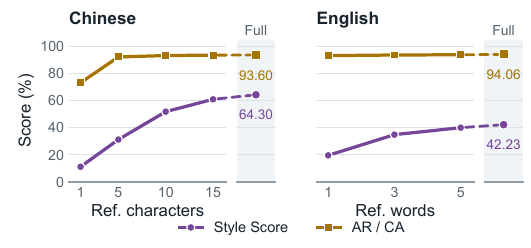}
        \caption{Style Score and recognition accuracy (Chinese AR and English CA) by reference length. Dashed lines connect the scores at 15 Chinese characters or five English words to the full-reference scores in Table~\ref{tab:generation_quantitative}.}
        \label{fig:style_reference_length_curves}
    \end{minipage}\hfill
    \begin{minipage}[t]{0.49\textwidth}
        \vspace{0pt}
        \centering
        \includegraphics[width=\linewidth]{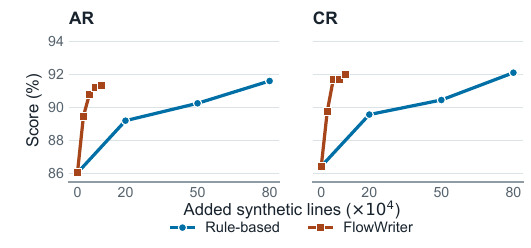}
        \caption{Recognition performance when augmenting the same real training set with rule-based or FlowWriter synthetic lines. Zero denotes training on real data alone, the shared starting point. The two panels show Accurate Rate (AR) and Correct Rate (CR), respectively.}
        \label{fig:downstream_augmentation_trend}
    \end{minipage}
\end{figure*}

\noindent\textbf{Flow Matching Objective.} With the same $\hat{\mathbf{x}}_0$ parameterization, computing the loss on velocity raises Line SC from 27.6\% to 51.3\%, AR from 84.7\% to 89.1\%, and CR from 85.2\% to 89.7\%. Under the linear probability path in Sec.~\ref{sec:method}, the velocity loss weights the squared error in $\mathbf{x}_0$ by $1/t^{2}$. This gives greater weight to errors at low noise levels, where the model refines the details of the trajectory.

\noindent\textbf{Boundary Tokens and Local Progress.} Removing boundary tokens lowers AR from 89.1\% to 88.1\% and CR from 89.7\% to 88.7\%. Removing local progress has a smaller effect, reducing AR and CR to 88.9\% and 89.4\%, respectively. Line SC changes little in either case, falling from 51.3\% to 50.9\% without boundary tokens and to 51.2\% without local progress. Both cues thus contribute more to readability than to writer identification. The larger effect of boundary tokens suggests that explicitly marking the transition between characters is particularly helpful.

\noindent\textbf{Style and Content Rewards.} Style-only NFT raises Line SC from 51.3\% to 66.3\%. AR increases from 89.1\% to 89.6\% and CR from 89.7\% to 90.1\%. Adding character feedback raises AR to 93.6\% and CR to 94.0\% on the independent line recognizer, gains of 4.0 and 3.9 percentage points, respectively. Line SC falls by 2.0 percentage points to 64.3\%, still 13.0 points above the base model. Thus, \emph{character feedback improves readability while preserving most of the gain in writer identification}. Figure~\ref{fig:nft_before_after_qualitative} illustrates the improvement in character structure. In the red boxes, strokes that were ambiguous in the base model's output more closely resemble the target after joint post-training.

\noindent\textbf{Duration Control.} Replacing the writer-conditioned duration predictor with the mean point count for each character reduces Line SC by 2.6 percentage points and AR/CR by 1.2 points each under the base objective. The predictor also reduces the mean absolute error in the point count per character from 5.904 to 5.196 on held-out writers, an absolute reduction of 0.708 points. These gains suggest that the distribution of points across characters carries information about the writer's style. The predictor assigns trajectory points to characters, and the joint generator learns their spatial arrangement and connecting motion.

\noindent\textbf{Effect of Style Reference Length.}
We use style references of 1, 5, 10, or 15 characters for Chinese and 1, 3, or 5 words for English. The full reference uses up to 800 trajectory points, and all references are blank padded to 800 points. Each paired comparison uses the same target text, reference writer, and sampling seed. Figure~\ref{fig:style_reference_length_examples} first examines practical visual utility. A single Chinese character or English word provides limited evidence of the writer's characteristic stroke shapes, slant, and spacing. With five Chinese characters or three English words, the generated lines are legible and capture these visible attributes. Additional reference content produces little readily visible change in the displayed cases, identifying five Chinese characters and three English words as practical reference lengths.

Writer identification continues to improve with longer references (Fig.~\ref{fig:style_reference_length_curves}). Chinese Style Score rises from 31.25\% at five characters to 51.83\% at ten and 60.95\% at fifteen, approaching 64.30\% with the full reference. English Style Score rises from 34.87\% at three words to 40.02\% at five, narrowing the gap to the full reference from 7.36 to 2.21 percentage points. Content recognition approaches full-reference performance earlier. Chinese AR reaches 92.19\% at five characters and 93.23\% at ten, within 1.41 and 0.37 points of the full reference, respectively. English CA reaches 93.64\% at three words, within 0.42 points. Thus, longer references mainly improve writer identification, especially for Chinese.

\subsection{Downstream Benefit of Synthetic Data}
\label{sec:results_downstream}

To evaluate how synthetic data affect Chinese handwriting recognition, we augment the same set of approximately 43K real lines with either rule-based or FlowWriter samples. Training on real lines alone provides the baseline. All settings use the same three-layer LSTM recognizer with 256 hidden units per layer, CTC objective, and optimization protocol. This downstream recognizer is separate from the fixed generation evaluator in Sec.~\ref{sec:experiment_compared_methods}. Synthetic target text is sampled from 20,000 sentences in the People's Daily corpus, retaining at most 30 characters per sentence and replacing out-of-dictionary characters with randomly selected valid ones. For each sentence, five writers are randomly selected from CASIA-OLHWDB writers 0 to 999 as style references. The remaining 200 writers are held out for recognition evaluation.

The rule-based baseline follows recognition-oriented character concatenation \cite{peng2023recognition} and the layout template procedure used in DiffInk \cite{pan2026diffink}. For each target sentence, it randomly selects a real text line as the layout template, samples isolated character trajectories from CASIA-OLHWDB 1.0--1.2, and places them at the template's character bounding boxes. This preserves coarse placement but does not model natural motion across character boundaries. FlowWriter instead generates a complete trajectory for each target sentence, including inter-character motion and writer-conditioned timing. For both strategies, synthetic lines are added to the same real training set, with their number varied to measure the resulting recognition improvement.

In Fig.~\ref{fig:downstream_augmentation_trend}, zero added lines corresponds to the shared real data baseline of 86.05\% AR and 86.44\% CR. Adding 25K FlowWriter lines yields 89.47\% AR and 89.77\% CR, exceeding the 200K rule-based condition by 0.27 and 0.20 points with one eighth as many synthetic lines. At 100K lines, FlowWriter reaches 91.30\% AR and 92.00\% CR, improvements of 5.25 and 5.56 points over the real data baseline. Rule-based composition reaches 91.60\% AR and 92.10\% CR with 800K added lines. With \emph{one eighth as many synthetic lines}, FlowWriter remains within 0.30 AR points and 0.10 CR points of the 800K rule-based result. These results suggest that jointly generated trajectories can reduce the amount of synthetic data needed for recognition training.

\newpage
\section{Conclusion}
\label{sec:conclusion}

\subsubsection*{Summary.} We presented FlowWriter, a conditional flow matching framework for online handwritten text line generation. Our main contribution is a strongly tagged representation that allows the model to generate an entire line jointly while keeping track of the points assigned to each character. A writer-conditioned duration predictor determines how many points to allocate to each character. Within the resulting intervals, boundary tokens and local progress distinguish even adjacent occurrences of the same character. Through a character-to-line curriculum, the model first learns individual glyphs and then learns how their shapes, spacing, and connecting strokes vary in continuous writing.

The same representation also makes it possible to supervise individual characters within a generated line. During post-training, we use the assigned intervals to obtain feedback from a character recognizer and combine it with a line-level style reward. Compared with style-only post-training, this joint reward improved AR and CR on Chinese lines by 4.0 and 3.9 percentage points, respectively, while retaining most of the gain in writer identification accuracy.

Separately trained Chinese and English models outperformed the baselines in both readability and writer identification. The generated trajectories also proved useful for training a Chinese handwriting recognizer. Adding 100K FlowWriter lines to the real training set yielded accuracy close to that obtained with 800K lines assembled from isolated characters using real layouts.

\subsubsection*{Limitations and Future Work.}
Although the current limit of 2,300 trajectory points per line accommodates most everyday handwriting tasks, we have yet to explore how well FlowWriter preserves a writer's style over exceptionally long lines. Since the Chinese and English models share the same trajectory representation, a natural next step is to train a single multilingual model using consistent character boundary annotations across datasets.

Our sampler uses 50 Euler steps per line, which may limit its use in interactive writing. Drawing on consistency models~\cite{song2023consistency}, shortcut models~\cite{frans2025one,lin2026shortcutting}, and MeanFlow~\cite{geng2025mean}, we plan to investigate whether FlowWriter can preserve legibility and writer style in just a few steps.

\clearpage
\section*{Acknowledgments}

This work is supported by the Natural Science Foundation of China (NSFC)
Grant No.~62276258.

The authors used OpenAI Codex to help draft and edit the abstract, introduction, method, results, and conclusion. AI tools also assisted with training optimization and experiment management. The authors used large language models to prepare the borders in Fig.~\ref{fig:handwritten_lines}, format the layout and colors of Fig.~\ref{fig:qualitative_line_generation}, and plot the curves in Fig.~\ref{fig:style_reference_length_curves}. The handwriting trajectories and plotted scores come from the reported experiments.

\IEEEtriggeratref{57}
\bibliographystyle{IEEEtran}
\bibliography{IEEEabrv,references}

@STRING{IEEE_J_SPL        = "{IEEE} Signal Process. Lett."}

@STRING{IEEE_J_ASSP       = "{IEEE} Trans. Acoust., Speech, Signal Process."}

@STRING{IEEE_J_NNLS       = "{IEEE} Trans. Neural Netw. Learn. Syst."}

@STRING{IEEE_J_MM         = "{IEEE} Trans. Multimedia"}

@STRING{IEEE_J_PAMI       = "{IEEE} Trans. Pattern Anal. Mach. Intell."}

@inproceedings{ren2025decoupling,
  title={Decoupling Layout from Glyph in Online {Chinese} Handwriting Generation},
  author={Ren, Minsi and Zhang, Yan-Ming and Chen, Yi},
  booktitle={Proc. Int. Conf. Learn. Representations (ICLR)},
  year={2025}
}

@inproceedings{aksan2018deepwriting,
  title={{DeepWriting}: Making Digital Ink Editable via Deep Generative Modeling},
  author={Aksan, Emre and Pece, Fabrizio and Hilliges, Otmar},
  booktitle={Proc. CHI Conf. Hum. Factors Comput. Syst.},
  pages={1--14},
  year={2018},
  doi={10.1145/3173574.3173779}
}

@article{kang2021content,
  title={Content and Style Aware Generation of Text-Line Images for Handwriting Recognition},
  author={Kang, Lei and Riba, Pau and Rusi{\~n}ol, Mar{\c c}al and Forn{\'e}s, Alicia and Villegas, Mauricio},
  journal=IEEE_J_PAMI,
  volume={44},
  number={12},
  pages={8846--8860},
  year={2022},
  doi={10.1109/TPAMI.2021.3122572}
}

@article{zhang2017drawing,
  title={Drawing and Recognizing {Chinese} Characters with Recurrent Neural Network},
  author={Zhang, Xu-Yao and Yin, Fei and Zhang, Yan-Ming and Liu, Cheng-Lin and Bengio, Yoshua},
  journal=IEEE_J_PAMI,
  volume={40},
  number={4},
  pages={849--862},
  year={2018},
  doi={10.1109/TPAMI.2017.2695539}
}

@article{2021Write,
  title={{Write Like You}: Synthesizing Your Cursive Online {Chinese} Handwriting via Metric-Based Meta Learning},
  author={Tang, Shusen and Lian, Zhouhui},
  journal={Comput. Graph. Forum},
  volume={40},
  number={2},
  pages={141--151},
  year={2021},
  doi={10.1111/cgf.142621}
}

@inproceedings{ren2023diff,
  title={{Diff-Writer}: A Diffusion Model-Based Stylized Online Handwritten {Chinese} Character Generator},
  author={Ren, Min-Si and Zhang, Yan-Ming and Wang, Qiu-Feng and Yin, Fei and Liu, Cheng-Lin},
  booktitle={Proc. Int. Conf. Neural Inf. Process. (ICONIP)},
  pages={86--100},
  year={2023},
  doi={10.1007/978-981-99-8141-0_7}
}

@misc{graves2013generating,
  title={Generating Sequences with Recurrent Neural Networks},
  author={Graves, Alex},
  year={2013},
  note={{arXiv}:1308.0850},
  doi={10.48550/arXiv.1308.0850}
}

@inproceedings{kotani2020generating,
  title={Generating Handwriting via Decoupled Style Descriptors},
  author={Kotani, Atsunobu and Tellex, Stefanie and Tompkin, James},
  booktitle={Proc. Eur. Conf. Comput. Vis. (ECCV)},
  pages={764--780},
  year={2020},
  doi={10.1007/978-3-030-58610-2_45}
}

@inproceedings{tolosana2021deepwritesyn,
  title={{DeepWriteSYN}: On-Line Handwriting Synthesis via Deep Short-Term Representations},
  author={Tolosana, Ruben and Delgado-Santos, Paula and Perez-Uribe, Andres and Vera-Rodriguez, Ruben and Fierrez, Julian and Morales, Aythami},
  booktitle={Proc. AAAI Conf. Artif. Intell.},
  volume={35},
  number={1},
  pages={600--608},
  year={2021},
  doi={10.1609/aaai.v35i1.16139}
}

@article{2019FontRNN,
  title={{FontRNN}: Generating Large-Scale {Chinese} Fonts via Recurrent Neural Network},
  author={Tang, Shusen and Xia, Zeqing and Lian, Zhouhui and Tang, Yingmin and Xiao, Jianguo},
  journal={Comput. Graph. Forum},
  volume={38},
  number={7},
  pages={567--577},
  year={2019},
  doi={10.1111/cgf.13861}
}

@inproceedings{dai2023disentangling,
  title={Disentangling Writer and Character Styles for Handwriting Generation},
  author={Dai, Gang and Zhang, Yifan and Wang, Qingfeng and Du, Qing and Yu, Zhuliang and Liu, Zhuoman and Huang, Shuangping},
  booktitle={Proc. IEEE/CVF Conf. Comput. Vis. Pattern Recognit. (CVPR)},
  pages={5977--5986},
  year={2023},
  doi={10.1109/CVPR52729.2023.00579}
}

@inproceedings{gan2021higan,
  title={{HiGAN}: Handwriting Imitation Conditioned on Arbitrary-Length Texts and Disentangled Styles},
  author={Gan, Ji and Wang, Weiqiang},
  booktitle={Proc. AAAI Conf. Artif. Intell.},
  volume={35},
  number={9},
  pages={7484--7492},
  year={2021},
  doi={10.1609/aaai.v35i9.16917}
}

@inproceedings{sohl2015deep,
  title={Deep Unsupervised Learning Using Nonequilibrium Thermodynamics},
  author={Sohl-Dickstein, Jascha and Weiss, Eric A. and Maheswaranathan, Niru and Ganguli, Surya},
  booktitle={Proc. Int. Conf. Mach. Learn. (ICML)},
  volume={37},
  pages={2256--2265},
  year={2015}
}

@inproceedings{ho2020denoising,
  title={Denoising Diffusion Probabilistic Models},
  author={Ho, Jonathan and Jain, Ajay and Abbeel, Pieter},
  booktitle={Adv. Neural Inf. Process. Syst.},
  volume={33},
  pages={6840--6851},
  year={2020}
}

@inproceedings{das2023chirodiff,
  title={{ChiroDiff}: Modelling Chirographic Data with Diffusion Models},
  author={Das, Ayan and Yang, Yongxin and Hospedales, Timothy and Xiang, Tao and Song, Yi-Zhe},
  booktitle={Proc. Int. Conf. Learn. Representations (ICLR)},
  year={2023}
}

@inproceedings{lipman2023flow,
  title={Flow Matching for Generative Modeling},
  author={Lipman, Yaron and Chen, Ricky T. Q. and Ben-Hamu, Heli and Nickel, Maximilian and Le, Matthew},
  booktitle={Proc. Int. Conf. Learn. Representations (ICLR)},
  year={2023}
}

@inproceedings{li2025back,
  title={Back to Basics: Let Denoising Generative Models Denoise},
  author={Li, Tianhong and He, Kaiming},
  booktitle={Proc. IEEE/CVF Conf. Comput. Vis. Pattern Recognit. (CVPR)},
  pages={36115--36125},
  year={2026}
}

@inproceedings{black2023ddpo,
  title={Training Diffusion Models with Reinforcement Learning},
  author={Black, Kevin and Janner, Michael and Du, Yilun and Kostrikov, Ilya and Levine, Sergey},
  booktitle={Proc. Int. Conf. Learn. Representations (ICLR)},
  year={2024}
}

@inproceedings{zheng2026diffusionnft,
  title={{DiffusionNFT}: Online Diffusion Reinforcement with Forward Process},
  author={Zheng, Kaiwen and Chen, Huayu and Ye, Haotian and Wang, Haoxiang and Zhang, Qinsheng and Jiang, Kai and Su, Hang and Ermon, Stefano and Zhu, Jun and Liu, Ming-Yu},
  booktitle={Proc. Int. Conf. Learn. Representations (ICLR)},
  year={2026}
}

@inproceedings{pan2026diffink,
  title={{DiffInk}: Glyph- and Style-Aware Latent Diffusion Transformer for Text to Online Handwriting Generation},
  author={Pan, Wei and He, Huiguo and Cheng, Hiuyi and Shi, Yilin and Jin, Lianwen},
  booktitle={Proc. Int. Conf. Learn. Representations (ICLR)},
  year={2026}
}

@inproceedings{song2023consistency,
  title={Consistency Models},
  author={Song, Yang and Dhariwal, Prafulla and Chen, Mark and Sutskever, Ilya},
  booktitle={Proc. Int. Conf. Mach. Learn. (ICML)},
  pages={32211--32252},
  year={2023}
}

@inproceedings{frans2025one,
  title={One Step Diffusion via Shortcut Models},
  author={Frans, Kevin and Hafner, Danijar and Levine, Sergey and Abbeel, Pieter},
  booktitle={Proc. Int. Conf. Learn. Representations (ICLR)},
  year={2025}
}

@inproceedings{geng2025mean,
  title={Mean Flows for One-step Generative Modeling},
  author={Geng, Zhengyang and Deng, Mingyang and Bai, Xingjian and Kolter, J. Zico and He, Kaiming},
  booktitle={Adv. Neural Inf. Process. Syst. (NeurIPS)},
  year={2025}
}

@inproceedings{lin2026shortcutting,
  title={On the Design of One-Step Diffusion via Shortcutting Flow Paths},
  author={Lin, Haitao and Hu, Peiyan and Ren, Minsi and Gao, Zhifeng and Ma, Zhi-Ming and Ke, Guolin and Wu, Tailin and Li, Stan Z.},
  booktitle={Proc. Int. Conf. Learn. Representations (ICLR)},
  year={2026}
}

@article{2020Imitator,
  title={{Deep Imitator}: Handwriting Calligraphy Imitation via Deep Attention Networks},
  author={Zhao, Bocheng and Tao, Jianhua and Yang, Minghao and Tian, Zhengkun and Fan, Cunhang and Bai, Ye},
  journal={Pattern Recognit.},
  volume={104},
  year={2020},
  note={Art. no. 107080},
  doi={10.1016/j.patcog.2019.107080}
}

@inproceedings{ha2018sketch,
  title={A Neural Representation of Sketch Drawings},
  author={Ha, David and Eck, Douglas},
  booktitle={Proc. Int. Conf. Learn. Representations (ICLR)},
  year={2018}
}

@inproceedings{aksan2020cose,
  title={{CoSE}: Compositional Stroke Embeddings},
  author={Aksan, Emre and Deselaers, Thomas and Tagliasacchi, Andrea and Hilliges, Otmar},
  booktitle={Adv. Neural Inf. Process. Syst.},
  volume={33},
  pages={10041--10052},
  year={2020}
}

@inproceedings{bhunia2021transformers,
  title={Handwriting Transformers},
  author={Bhunia, Ankan Kumar and Khan, Salman and Cholakkal, Hisham and Anwer, Rao Muhammad and Khan, Fahad Shahbaz and Shah, Mubarak},
  booktitle={Proc. IEEE/CVF Int. Conf. Comput. Vis. (ICCV)},
  pages={1066--1074},
  year={2021},
  doi={10.1109/ICCV48922.2021.00112}
}

@inproceedings{davis2020textstyle,
  title={Text and Style Conditioned {GAN} for the Generation of Offline-Handwriting Lines},
  author={Davis, Brian and Morse, Bryan and Price, Brian and Tensmeyer, Chris and Wigington, Curtis and Jain, Rajiv},
  booktitle={Proc. Brit. Mach. Vis. Conf. (BMVC)},
  paper={174},
  year={2020},
  doi={10.5244/C.34.174}
}

@inproceedings{kang2020ganwriting,
  title={{GANwriting}: Content-Conditioned Generation of Styled Handwritten Word Images},
  author={Kang, Lei and Riba, Pau and Wang, Yaxing and Rusi{\~n}ol, Mar{\c c}al and Forn{\'e}s, Alicia and Villegas, Mauricio},
  booktitle={Proc. Eur. Conf. Comput. Vis. (ECCV)},
  pages={273--289},
  year={2020},
  doi={10.1007/978-3-030-58592-1_17}
}

@inproceedings{yang2024fontdiffuser,
  title={{FontDiffuser}: One-Shot Font Generation via Denoising Diffusion with Multi-Scale Content Aggregation and Style Contrastive Learning},
  author={Yang, Zhenhua and Peng, Dezhi and Kong, Yuxin and Zhang, Yuyi and Yao, Cong and Jin, Lianwen},
  booktitle={Proc. AAAI Conf. Artif. Intell.},
  volume={38},
  number={7},
  pages={6603--6611},
  year={2024},
  doi={10.1609/aaai.v38i7.28482}
}

@inproceedings{liu2023rectified,
  title={Flow Straight and Fast: Learning to Generate and Transfer Data with Rectified Flow},
  author={Liu, Xingchao and Gong, Chengyue and Liu, Qiang},
  booktitle={Proc. Int. Conf. Learn. Representations (ICLR)},
  year={2023}
}

@inproceedings{clark2024draft,
  title={Directly Fine-Tuning Diffusion Models on Differentiable Rewards},
  author={Clark, Kevin and Vicol, Paul and Swersky, Kevin and Fleet, David J.},
  booktitle={Proc. Int. Conf. Learn. Representations (ICLR)},
  year={2024}
}

@inproceedings{khosla2020supcon,
  title={Supervised Contrastive Learning},
  author={Khosla, Prannay and Teterwak, Piotr and Wang, Chen and Sarna, Aaron and Tian, Yonglong and Isola, Phillip and Maschinot, Aaron and Liu, Ce and Krishnan, Dilip},
  booktitle={Adv. Neural Inf. Process. Syst.},
  volume={33},
  pages={18661--18673},
  year={2020}
}

@inproceedings{liu2011casia,
  title={{CASIA} Online and Offline {Chinese} Handwriting Databases},
  author={Liu, Cheng-Lin and Yin, Fei and Wang, Da-Han and Wang, Qiu-Feng},
  booktitle={Proc. Int. Conf. Document Anal. Recognit. (ICDAR)},
  pages={37--41},
  year={2011},
  doi={10.1109/ICDAR.2011.17}
}

@inproceedings{yin2013icdar,
  title={{ICDAR} 2013 {Chinese} Handwriting Recognition Competition},
  author={Yin, Fei and Wang, Qiu-Feng and Zhang, Xu-Yao and Liu, Cheng-Lin},
  booktitle={Proc. Int. Conf. Document Anal. Recognit. (ICDAR)},
  pages={1464--1470},
  year={2013},
  doi={10.1109/ICDAR.2013.218}
}

@inproceedings{graves2006ctc,
  title={Connectionist Temporal Classification: Labelling Unsegmented Sequence Data with Recurrent Neural Networks},
  author={Graves, Alex and Fern{\'a}ndez, Santiago and Gomez, Faustino and Schmidhuber, J{\"u}rgen},
  booktitle={Proc. Int. Conf. Mach. Learn. (ICML)},
  pages={369--376},
  year={2006},
  doi={10.1145/1143844.1143891}
}

@article{douglas1973algorithms,
  title={Algorithms for the Reduction of the Number of Points Required to Represent a Digitized Line or its Caricature},
  author={Douglas, David H. and Peucker, Thomas K.},
  journal={Cartographica},
  volume={10},
  number={2},
  pages={112--122},
  year={1973},
  doi={10.3138/FM57-6770-U75U-7727}
}

@inproceedings{ronneberger2015unet,
  title={{U-Net}: Convolutional Networks for Biomedical Image Segmentation},
  author={Ronneberger, Olaf and Fischer, Philipp and Brox, Thomas},
  booktitle={Proc. Int. Conf. Med. Image Comput. Comput. Assist. Interv. (MICCAI)},
  pages={234--241},
  year={2015},
  doi={10.1007/978-3-319-24574-4_28}
}

@inproceedings{nikolaidou2023wordstylist,
  title={{WordStylist}: Styled Verbatim Handwritten Text Generation with Latent Diffusion Models},
  author={Nikolaidou, Konstantina and Retsinas, George and Christlein, Vincent and Seuret, Mathias and Sfikas, Giorgos and Smith, Elisa Barney and Mokayed, Hamam and Liwicki, Marcus},
  booktitle={Proc. Int. Conf. Document Anal. Recognit. (ICDAR)},
  pages={384--401},
  year={2023},
  doi={10.1007/978-3-031-41679-8_22}
}

@inproceedings{nikolaidou2024diffusionpen,
  title={{DiffusionPen}: Towards Controlling the Style of Handwritten Text Generation},
  author={Nikolaidou, Konstantina and Retsinas, George and Sfikas, Giorgos and Liwicki, Marcus},
  booktitle={Proc. Eur. Conf. Comput. Vis. (ECCV)},
  pages={417--434},
  year={2024},
  doi={10.1007/978-3-031-73013-9_24}
}

@article{lin2007style,
  title={Style-Preserving {English} Handwriting Synthesis},
  author={Lin, Zhouchen and Wan, Liang},
  journal={Pattern Recognit.},
  volume={40},
  number={7},
  pages={2097--2109},
  year={2007},
  doi={10.1016/j.patcog.2006.11.024}
}

@article{haines2016mytext,
  title={My Text in Your Handwriting},
  author={Haines, Tom S. F. and {Mac Aodha}, Oisin and Brostow, Gabriel J.},
  journal={ACM Trans. Graph.},
  volume={35},
  number={3},
  pages={1--18},
  year={2016},
  doi={10.1145/2886099}
}

@inproceedings{chung2015recurrent,
  title={A Recurrent Latent Variable Model for Sequential Data},
  author={Chung, Junyoung and Kastner, Kyle and Dinh, Laurent and Goel, Kratarth and Courville, Aaron C. and Bengio, Yoshua},
  booktitle={Adv. Neural Inf. Process. Syst.},
  volume={28},
  pages={2980--2988},
  year={2015}
}

@inproceedings{kanda2020what,
  title={What is the Reward for Handwriting? -- {A} Handwriting Generation Model Based on Imitation Learning},
  author={Kanda, Keisuke and Iwana, Brian Kenji and Uchida, Seiichi},
  booktitle={Proc. Int. Conf. Frontiers Handwriting Recognit. (ICFHR)},
  pages={109--114},
  year={2020},
  doi={10.1109/ICFHR2020.2020.00030}
}

@inproceedings{patil2022natural,
  title={Natural Handwriting Style Generation with Author Adaptation},
  author={Patil, Vijayalaxmi and Ghosh, Tamoghna and Abdelhak, Sherine and Kuo, Chia-Hung S.},
  booktitle={Proc. IEEE Int. Conf. Syst., Man, Cybern. (SMC)},
  pages={955--961},
  year={2022},
  doi={10.1109/SMC53654.2022.9945138}
}

@misc{luhman2020diffusion,
  title={Diffusion Models for Handwriting Generation},
  author={Luhman, Troy and Luhman, Eric},
  year={2020},
  note={{arXiv}:2011.06704},
  doi={10.48550/arXiv.2011.06704}
}

@inproceedings{alonso2019adversarial,
  title={Adversarial Generation of Handwritten Text Images Conditioned on Sequences},
  author={Alonso, Eloi and Moysset, Bastien and Messina, Ronaldo},
  booktitle={Proc. Int. Conf. Document Anal. Recognit. (ICDAR)},
  pages={481--486},
  year={2019},
  doi={10.1109/ICDAR.2019.00083}
}

@inproceedings{fogel2020scrabblegan,
  title={{ScrabbleGAN}: Semi-Supervised Varying Length Handwritten Text Generation},
  author={Fogel, Sharon and Averbuch-Elor, Hadar and Cohen, Sarel and Mazor, Shai and Litman, Roee},
  booktitle={Proc. IEEE/CVF Conf. Comput. Vis. Pattern Recognit. (CVPR)},
  pages={4323--4332},
  year={2020},
  doi={10.1109/CVPR42600.2020.00438}
}

@article{liu2021handwritten,
  title={Handwritten Text Generation via Disentangled Representations},
  author={Liu, Xiyan and Meng, Gaofeng and Xiang, Shiming and Pan, Chunhong},
  journal=IEEE_J_SPL,
  volume={28},
  pages={1838--1842},
  year={2021},
  doi={10.1109/LSP.2021.3109541}
}

@inproceedings{zdenek2021jokergan,
  title={{JokerGAN}: Memory-Efficient Model for Handwritten Text Generation with Text Line Awareness},
  author={Zdenek, Jan and Nakayama, Hideki},
  booktitle={Proc. ACM Int. Conf. Multimedia},
  pages={5655--5663},
  year={2021},
  doi={10.1145/3474085.3475713}
}

@inproceedings{mattick2021smartpatch,
  title={{SmartPatch}: Improving Handwritten Word Imitation with Patch Discriminators},
  author={Mattick, Alexander and Mayr, Martin and Seuret, Mathias and Maier, Andreas and Christlein, Vincent},
  booktitle={Proc. Int. Conf. Document Anal. Recognit. (ICDAR)},
  pages={268--283},
  year={2021},
  doi={10.1007/978-3-030-86549-8_18}
}

@article{gan2023higanplus,
  title={{HiGAN+}: Handwriting Imitation {GAN} with Disentangled Representations},
  author={Gan, Ji and Wang, Weiqiang and Leng, Jiaxu and Gao, Xinbo},
  journal={ACM Trans. Graph.},
  volume={42},
  number={1},
  pages={1--17},
  year={2023},
  doi={10.1145/3550070}
}

@article{luo2023slogan,
  title={{SLOGAN}: Handwriting Style Synthesis for Arbitrary-Length and Out-of-Vocabulary Text},
  author={Luo, Canjie and Zhu, Yuanzhi and Jin, Lianwen and Li, Zhe and Peng, Dezhi},
  journal=IEEE_J_NNLS,
  volume={34},
  number={11},
  pages={8503--8515},
  year={2023},
  doi={10.1109/TNNLS.2022.3151477}
}

@inproceedings{wang2023affganwriting,
  title={{AFFGANwriting}: A Handwriting Image Generation Method Based on Multi-Feature Fusion},
  author={Wang, Heng and Wang, Yiming and Wei, Hongxi},
  booktitle={Proc. Int. Conf. Document Anal. Recognit. (ICDAR)},
  pages={302--312},
  year={2023},
  doi={10.1007/978-3-031-41685-9_19}
}

@inproceedings{wang2025glgan,
  title={{GL-GAN}: Perceiving and Integrating Global and Local Styles for Handwritten Text Generation with Mamba},
  author={Wang, Yiming and Wei, Hongxi and Wang, Heng and Sun, Shiwen and He, Chao},
  booktitle={Proc. Int. Conf. Comput. Linguist. (COLING)},
  pages={2434--2444},
  year={2025}
}

@article{krishnan2023textstylebrush,
  title={{TextStyleBrush}: Transfer of Text Aesthetics from a Single Example},
  author={Krishnan, Praveen and Kovvuri, Rama and Pang, Guan and Vassilev, Boris and Hassner, Tal},
  journal=IEEE_J_PAMI,
  volume={45},
  number={7},
  pages={9122--9134},
  year={2023},
  doi={10.1109/TPAMI.2023.3239736}
}

@inproceedings{wang2022approach,
  title={An Approach Based on Transformer and Deformable Convolution for Realistic Handwriting Samples Generation},
  author={Wang, Yiming and Wang, Heng and Sun, Shiwen and Wei, Hongxi},
  booktitle={Proc. Int. Conf. Pattern Recognit. (ICPR)},
  pages={1457--1463},
  year={2022},
  doi={10.1109/ICPR56361.2022.9956551}
}

@inproceedings{pippi2023handwritten,
  title={Handwritten Text Generation from Visual Archetypes},
  author={Pippi, Vittorio and Cascianelli, Silvia and Cucchiara, Rita},
  booktitle={Proc. IEEE/CVF Conf. Comput. Vis. Pattern Recognit. (CVPR)},
  pages={22458--22467},
  year={2023},
  doi={10.1109/CVPR52729.2023.02151}
}

@article{vanherle2025vatrplus,
  title={{VATr++}: Choose Your Words Wisely for Handwritten Text Generation},
  author={Vanherle, Bram and Pippi, Vittorio and Cascianelli, Silvia and Michiels, Nick and {Van Reeth}, Frank and Cucchiara, Rita},
  journal=IEEE_J_PAMI,
  volume={47},
  number={2},
  pages={934--948},
  year={2025},
  doi={10.1109/TPAMI.2024.3481154}
}

@inproceedings{zdenek2023handwritten,
  title={Handwritten Text Generation with Character-Specific Encoding for Style Imitation},
  author={Zdenek, Jan and Nakayama, Hideki},
  booktitle={Proc. Int. Conf. Document Anal. Recognit. (ICDAR)},
  pages={313--329},
  year={2023},
  doi={10.1007/978-3-031-41679-8_18}
}

@inproceedings{pippi2025zeroshot,
  title={Zero-Shot Styled Text Image Generation, but Make It Autoregressive},
  author={Pippi, Vittorio and Quattrini, Fabio and Cascianelli, Silvia and Tonioni, Alessio and Cucchiara, Rita},
  booktitle={Proc. IEEE/CVF Conf. Comput. Vis. Pattern Recognit. (CVPR)},
  pages={7910--7919},
  year={2025},
  doi={10.1109/CVPR52734.2025.00741}
}

@inproceedings{zhu2023conditional,
  title={Conditional Text Image Generation with Diffusion Models},
  author={Zhu, Yuanzhi and Li, Zhaohai and Wang, Tianwei and He, Mengchao and Yao, Cong},
  booktitle={Proc. IEEE/CVF Conf. Comput. Vis. Pattern Recognit. (CVPR)},
  pages={14235--14244},
  year={2023},
  doi={10.1109/CVPR52729.2023.01368}
}

@inproceedings{dai2024onedm,
  title={{One-DM}: One-Shot Diffusion Mimicker for Handwritten Text Generation},
  author={Dai, Gang and Zhang, Yifan and Ke, Quhui and Guo, Qiangya and Huang, Shuangping},
  booktitle={Proc. Eur. Conf. Comput. Vis. (ECCV)},
  pages={410--427},
  year={2024},
  doi={10.1007/978-3-031-73636-0_24}
}

@article{mayr2025zeroshot,
  title={Zero-Shot Paragraph-Level Handwriting Imitation with Latent Diffusion Models},
  author={Mayr, Martin and Dreier, Marcel and Kordon, Florian and Seuret, Mathias and Z{\"o}llner, Jochen and Wu, Fei and Maier, Andreas and Christlein, Vincent},
  journal={Int. J. Comput. Vis.},
  volume={133},
  number={10},
  pages={7054--7075},
  year={2025},
  doi={10.1007/s11263-025-02525-0}
}

@inproceedings{wang2026templateguided,
  title={Template-Guided Cascaded Diffusion for Stylized Handwritten {Chinese} Text-Line Generation},
  author={Wang, Honglie and Ren, Minsi and Zhang, Yan-Ming and Yin, Fei and Liu, Cheng-Lin},
  booktitle={Document Analysis and Recognition -- ICDAR 2025},
  series={Lecture Notes in Computer Science},
  volume={16023},
  pages={149--166},
  year={2026},
  doi={10.1007/978-3-032-04614-7_9}
}

@article{sakoe1978dynamic,
  title={Dynamic Programming Algorithm Optimization for Spoken Word Recognition},
  author={Sakoe, Hiroaki and Chiba, Seibi},
  journal=IEEE_J_ASSP,
  volume={26},
  number={1},
  pages={43--49},
  year={1978},
  doi={10.1109/TASSP.1978.1163055}
}

@article{peng2023recognition,
  title={Recognition of Handwritten {Chinese} Text by Segmentation: A Segment-Annotation-Free Approach},
  author={Peng, Dezhi and Jin, Lianwen and Ma, Weihong and Xie, Canyu and Zhang, Hesuo and Zhu, Shenggao and Li, Jing},
  journal=IEEE_J_MM,
  volume={25},
  pages={2368--2381},
  year={2023},
  doi={10.1109/TMM.2022.3146771}
}

@inproceedings{liwicki2005iam,
  title={{IAM-OnDB}: An On-Line {English} Sentence Database Acquired from Handwritten Text on a Whiteboard},
  author={Liwicki, Marcus and Bunke, Horst},
  booktitle={Proc. Int. Conf. Document Anal. Recognit. (ICDAR)},
  volume={2},
  pages={956--961},
  year={2005},
  doi={10.1109/ICDAR.2005.132}
}

@inproceedings{jungo2023character,
  title={Character Queries: A Transformer-Based Approach to On-line Handwritten Character Segmentation},
  author={Jungo, Michael and Wolf, Beat and Maksai, Andrii and Musat, Claudiu and Fischer, Andreas},
  booktitle={Proc. Int. Conf. Document Anal. Recognit. (ICDAR)},
  pages={98--114},
  year={2023},
  doi={10.1007/978-3-031-41676-7_6}
}

\end{document}